\documentclass[10pt,twocolumn,letterpaper]{article}

  \usepackage[pagenumbers]{cvpr} %

\usepackage{microtype}

\renewcommand{\paragraph}[1]{\vspace{.5em}\noindent\textbf{#1.}}

\usepackage{xspace}
\newcommand{\paper}{DPC\xspace}
\newcommand{\paperwam}{DPC-WAM\xspace}

\usepackage{soul}
\setuldepth{foobar}

\usepackage{booktabs}
\usepackage{subcaption}

\usepackage{pifont}
\newcommand{\cmark}{\ding{51}}  %
\newcommand{\xmark}{\ding{55}}  %
\usepackage{colortbl}  %
\definecolor{oursrow}{HTML}{DFE5F5}

\usepackage{graphicx}
\usepackage{duckuments}

\usepackage{tikz}
\definecolor{sienna}{HTML}{B4442A}
\newsavebox{\blockedbox}
\newcommand{\blocked}[2][4pt]{%
  \sbox{\blockedbox}{$\displaystyle #2$}%
  \rlap{\usebox{\blockedbox}}%
  \raisebox{-\dp\blockedbox}{%
    \begin{tikzpicture}
      \useasboundingbox (0,0) rectangle (\wd\blockedbox, \dimexpr\ht\blockedbox+\dp\blockedbox\relax);
      \clip (0,0) rectangle (\wd\blockedbox, \dimexpr\ht\blockedbox+\dp\blockedbox\relax);
      \foreach \i in {-20,...,40}
        \draw[sienna, line width=0.4pt] (\i*#1, 0) -- ++(60pt, 60pt);
    \end{tikzpicture}}%
}
\newcommand{\gradterm}[1]{\frac{\partial \mathcal{L}_b}{\partial #1}\frac{\partial #1}{\partial \theta}\vphantom{\frac{\partial \mathcal{L}_b}{\partial \mathcal{C}_{<b}}}}

\newcommand{\smallbreakparagraph}[1]{\smallbreak \noindent \textbf{#1}}

\definecolor{cvprblue}{rgb}{0.21,0.49,0.74}
\usepackage[pagebackref,breaklinks,colorlinks,allcolors=cvprblue]{hyperref}

\def\confName{CVPR}
\def\confYear{2027}

\title{Denoising Predictive Coding: End-to-End Generative World Models}

\makeatletter
\patchcmd{\@maketitle}{\vskip .375in}{\vskip 0in}{}{\PackageError{main}{title patch 1 failed}{}}
\patchcmd{\@maketitle}{\vspace*{24pt}}{\vspace*{18pt}}{}{\PackageError{main}{title patch 2 failed}{}}
\patchcmd{\@maketitle}{\vspace*{12pt}}{\vspace*{4pt}}{}{\PackageError{main}{title patch 3 failed}{}}
\makeatother
\newcommand{\authsep}{\hspace{0.6em}}%
\author{Dongwon Kim$^{1}$\authsep Yeho Gwon$^{2}$\authsep Gawon Seo$^{2}$\authsep Ying Wang$^{3}$\authsep Gaoyue Zhou$^{3}$\authsep Jeany Son$^{2}$\authsep Suha Kwak$^{2}$\\[0.2em]
$^{1}$KAIST \quad $^{2}$POSTECH \quad $^{3}$NYU \qquad {\normalsize\url{https://kdwonn.github.io/dpc/}}
}

\begin{document}
\maketitle
\begin{abstract}
World models predict how an environment evolves from past observations and actions, a basis for policy learning and planning. 
Real-world observations are partial and bury high-level structure in perceptual detail, calling for a stochastic world model whose representation is learned end to end with the dynamics.
However, existing stochastic world models predict in pixels or in reconstruction-oriented VAE features fixed before the dynamics are learned.
To address this, we propose Denoising Predictive Coding (\paper), which turns a video generative model into a Joint-Embedding Predictive Architecture (JEPA): its high-level representation is learned end to end by predictive coding with the denoising loss itself, the error in denoising future latents from past ones.
On real-world driving and navigation, \paper improves over a frozen representation and deterministic prediction.
\paperwam, our World-Action Model trained from scratch on 4,500 hours of robot data, is comparable to recent vision-language-action and world-action models with far fewer parameters.
\end{abstract}
    
\section{Introduction}
\label{sec:intro}

World models predict how an environment evolves from past observations and actions~\cite{ha2018world,hafner2023mastering}.
Such a model lets an agent learn a policy in imagination where real interaction is slow or unsafe, and plan at test time by searching over the counterfactual outcomes of its candidate actions before it acts in the world.
This promise has carried world models from games and simulators to driving, navigation, and robot manipulation~\cite{hu2023gaia,bar2025navigation,assran2025vjepa2,ye2026world,kim2026planning}.
The real world, however, makes world modeling hard in two ways.

First, the agent sees only part of the scene: occlusion, unobserved intent of other agents, and uncertain contact all leave several futures possible from the same observation~\cite{kaelbling1998planning}.
A deterministic predictor can only regress to the average of these futures, whereas a \emph{stochastic} world model represents a distribution over them rather than a single point estimate~\cite{babaeizadeh2018stochastic,denton2018stochastic}.
Second, in raw observations, the high-level structure of a scene, such as its objects and how they move, is buried in low-level perceptual detail that is hard to predict and matters little for acting.
Which part is structure and which is detail depends on how the environment evolves, so an encoder fixed before the dynamics are learned, whether pretrained for reconstruction~\cite{rombach2022high,esser2021taming} or for image semantics~\cite{oquab2024dinov2,simeoni2025dinov3}, cannot make this choice, and the world model on top of it predicts whatever that encoder happened to keep.
In contrast, an encoder trained \emph{end to end} with the world model lets prediction itself decide what the latent keeps.

\begin{figure}[t]
    \centering
    \includegraphics[width=\linewidth]{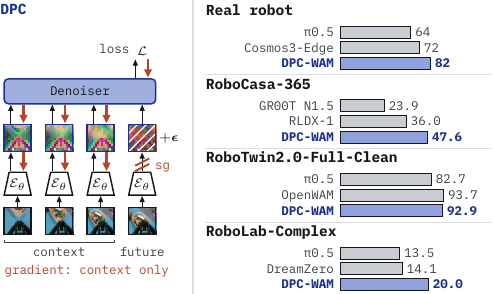}
    \caption{\textbf{Denoising Predictive Coding (\paper).} Left: the loss on a future frame trains the denoiser and, through the clean context of earlier frames only, the encoder; the gradient stops at the frame's own noisy input. Right: success rate (\%) of \paperwam, our World-Action Model, against prior VLAs and WAMs on a real robot and three simulation benchmarks; each panel has its own scale.}
    \label{fig:teaser}
\end{figure}

The two dominant lines of world models, video generative models and Joint-Embedding Predictive Architecture (JEPA), each start from one of these properties.
The stochastic world models that reach real-world scale today are video generative models~\cite{bar2025navigation,hu2023gaia,gao2024vista}, and recent World-Action Models (WAMs)~\cite{wang2026openwam, ye2026world} extend them to embodied systems by denoising future actions jointly with future frames.
These models encode frames with a pretrained tokenizer~\cite{rombach2022high} and train a diffusion or flow matching generator to denoise each future latent given the clean latents before it.
This recipe, known as teacher forcing~\cite{zheng2026causalrcm}, inherits the architectures and samplers of modern video generation.
Their encoder, however, is fixed before the generator begins to learn the dynamics of the environment.
JEPAs~\cite{lecun2022path,bardes2024vjepa} take the opposite approach and learn the representation through prediction itself.
However, JEPA world models either train the predictor that is actually used for planning on a frozen, separately pretrained encoder~\cite{assran2025vjepa2,zholus2026robojepa} or train the encoder and predictor jointly only in small simulated settings~\cite{sobal2025learning,maes2026leworldmodel}.
More importantly, most of them predict a single future embedding.

In short, the two lines have complementary strengths: video generative models are stochastic and reach real-world scale, while JEPAs learn their representation end to end by prediction. To our knowledge, these properties have not been brought together in a single world model.
This raises a central question: \emph{can the encoder of a video generative world model learn by predicting the future, as in a JEPA, so that one model has both properties at real-world scale?}
Unfreezing the encoder does not answer this:
An encoder trained end to end can lower the denoising loss without learning a predictive representation, simply by putting less information into the frame being predicted, which makes that frame easier to denoise.
The latent of an unfrozen encoder trained this way collapses onto a single channel (\cref{fig:rc_ablation}), the collapse known from self-supervised learning~\cite{chen2021exploring}.

To tackle this challenge, we consider predictive coding that 
tells us which signal to keep.
Born in signal processing~\cite{elias1955predictive,atal1970adaptive} and developed in neuroscience as a theory of perception~\cite{rao1999predictive,friston2005theory}, it learns a representation from the error in predicting its input from context.
Under this principle, the only useful signal in the denoising loss for the encoder is how informative the past latents are for predicting the future latent, not how easy that latent itself is to predict.
We hypothesize that restricting the encoder to this signal turns the teacher-forcing diffusion into predictive coding over time, with no new loss.

\begin{figure*}[t!]
    \centering
    \includegraphics[width=\linewidth]{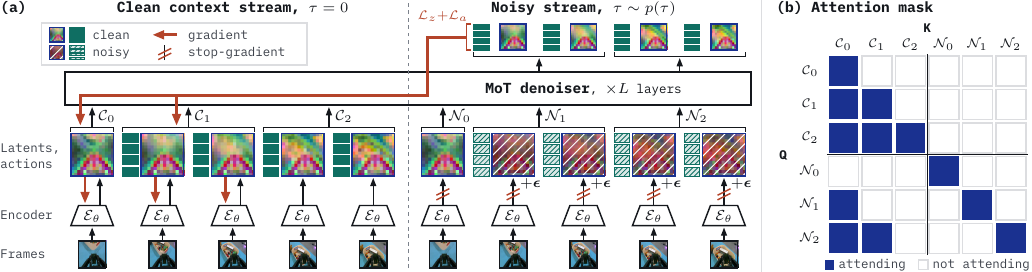}
    \caption{\textbf{Overview of \paper.}
    (a) One forward pass runs the MoT denoiser over a clean context stream and a noisy stream of the same clip.
    The noisy stream holds detached, noised latents and actions, so the gradient of the denoising loss returns to the encoder $\mathcal{E}_\theta$ only through the clean blocks that a noisy block reads (\cref{sec:formulation,sec:training}).
    (b) The block mask: a noisy block attends to itself and to all earlier clean blocks, never to its own clean copy.}
    \label{fig:overall}
\end{figure*}

To test this hypothesis, we propose Denoising Predictive Coding (\paper), which trains the encoder of a latent video denoiser by the error in denoising future latents from the clean latents before them, under the same teacher-forcing recipe and the same sampler (\cref{fig:teaser,fig:overall}).
Specifically, a single forward pass runs over a clean context stream and a noisy stream of each clip, in which each noisy frame attends to all earlier clean frames and to itself.
This layout readily turns any teacher-forcing diffusion model into a JEPA whose predictor is a denoiser: the source noise plays the role of the latent variable of the unobserved factors, and the denoiser conditioned on it gives a distribution over future latents rather than a single embedding.
The key design choice enabling end-to-end training without collapse here is a \emph{context-only gradient}: we stop the gradient at the noisy input, so the loss on a frame reaches the encoder only through the clean context of earlier frames. 
The encoder thus receives exactly the signal that predictive coding keeps, how well the past latents predict the future one, and never the signal that rewards a future latent that is itself easy to denoise.
Complementing the context-only gradient, an auxiliary denoising head denoises the latent several frames ahead, which adds a direct long-horizon target~\cite{xu2026next,gloeckle2024better}.

\paper also gives a unified framework for world modeling, spanning forecasting, action-conditioned world models, and WAMs, which conceptually differ only by whether action tokens are included in the input and output.
We evaluate it in all three settings.
On real-world driving and navigation, training the encoder end to end improves over keeping it frozen, and predicting a distribution improves over regressing a single future latent (\cref{tab:waymo}).
To our knowledge, this is the largest scale at which a JEPA has been trained end to end with its predictor used for control: we pretrain \paperwam, a WAM trained with \paper, on 4,500 hours of multi-robot data.
It achieves results comparable to recent vision-language-action (VLA) models and WAMs while using far fewer parameters, 1.5B in total, and being trained from scratch (\cref{tab:wam_sr,fig:real_robot}).
These results answer the question we posed: at real-world scale, one world model can be both stochastic and trained end to end, with an encoder that learns by predicting the future, as in JEPAs, without giving up the recipe of video generation.

\section{Related Work}
\label{sec:related}

\subsection{World model}

World models let an agent learn or plan behaviors by imagining the outcomes of its actions~\cite{ha2018world,hafner2019dream,micheli2022transformers,hafner2023mastering,hansen2023td}.

\paragraph{Video generative model}
Video generative world models~\cite{hu2023gaia,gao2024vista,bar2025navigation,bruce2024genie,valevski2024diffusion} inherit the recipe of latent video generation~\cite{rombach2022high,peebles2023scalable,chen2024gentron,yang2024cogvideox,chen2024diffusion,wan2025wan,zheng2026causalrcm}: a pretrained, fixed tokenizer encodes the frames, and a generator models the distribution of future latents given past ones.
Closest to our settings, NWM~\cite{bar2025navigation} and FlowWM~\cite{porcher2026flow} predict in the latent space of a frozen VAE and of a frozen DINOv3~\cite{simeoni2025dinov3}, respectively, so the dynamics objective cannot shape what the latent keeps.
\paper retains the denoiser architectures and the sampler of this recipe but trains the encoder together with the generator.

\paragraph{World-Action Model (WAM)}
WAMs carry this recipe into control by denoising future actions jointly with future frames~\cite{zhu2025unified,li2025unified,ye2026world,wang2026openwam,li2026causal,kim2026cosmos}, and their encoder commonly stays frozen as well~\cite{wang2026openwam,ye2026world,liu2026geact,lyu2026lda}.
UWM comes closest within this line: it updates its observation encoder, yet it denoises latents from a separate frozen VAE, so the representation that conditions the generator is not the one it predicts.
\paperwam shares one learned latent space between the context and the denoising target, and its skip head adopts the auxiliary long-horizon denoising of Next Forcing~\cite{xu2026next} so that a long-horizon target also reaches the encoder.

\paragraph{Joint Embedding Predictive Architecture (JEPA)}
JEPAs learn the representation through prediction in an embedding space rather than in pixels~\cite{lecun2022path,assran2023ijepa,bardes2024vjepa}.
JEPA world models train an action-conditioned predictor on a frozen encoder~\cite{zhou2024dino,assran2025vjepa2,terver2026what} or jointly with the encoder~\cite{sobal2025learning,maes2026leworldmodel,lanji2026unijepa}, but most regress a single future embedding.
Stochastic variants~\cite{huo2026flowjepa,rakhimov2026qantara} replace this regression with stochastic prediction and rely on SIGReg~\cite{balestriero2025lejepa} for collapse prevention.
Closest to ours, JEDI~\cite{lim2026jedi} trains a latent diffusion world model end-to-end through the conditioning, but it predicts only the next latent and requires a dedicated architecture, whereas \paper learns from every frame in the clip and works with any teacher-forcing model.
A model trained with \paper is also a stochastic JEPA that generates the future in its learned latent space: the source noise acts as the latent variable of the unobserved factors, and the denoiser as the predictor conditioned on it.

\subsection{Self-supervised learning}

An encoder trained against its own output can collapse to a constant representation, which self-supervised learning prevents with a regularizer on the embedding distribution~\cite{bardes2022vicreg,balestriero2025lejepa} or an asymmetry between two branches, such as a slow-moving target network or a stop-gradient~\cite{grill2020byol,chen2021exploring,assran2023ijepa,mur2026vjepa21,assran2025vjepa2,bardes2024vjepa,oquab2024dinov2,simeoni2025dinov3,caron2021dino}.
Diffusion objectives face the same risk: REPA-E~\cite{leng2025repae} observes that backpropagating the diffusion loss into a VAE simplifies its latent space, and therefore stops that gradient.
\paper takes the asymmetric route but applies it across time, where contrastive predictive coding~\cite{oord2018representation} relies on a contrastive loss: the stop-gradient separates the noisy input of a frame from the clean context of earlier frames, so the denoising loss keeps training the encoder through that context.
We compare it against a variant regularized with SIGReg in \cref{sec:experiment}.

\section{Method}
\label{sec:method}

\paper trains the encoder of a latent video denoiser under the teacher-forcing recipe of video generation, by changing where the denoising gradient reaches the encoder rather than what the denoiser predicts (\cref{fig:overall}).
We first write this recipe as one forward pass over a clean and a noisy stream, and show how it covers forecasting, action-conditioned world models and World-Action Models (\cref{sec:formulation}).
We then restrict the gradient of the encoder to the clean context and add an optional slow target (\cref{sec:training}).
Finally, we describe the model architecture (\cref{sec:architecture}).

\subsection{Formulation}
\label{sec:formulation}

We consider a clip of observations $\mathbf{O}$ and the actions taken along the clip if available.
Formally, an encoder $\mathcal{E}_\theta$ maps the clip to a sequence of latents $\mathbf{z}_0, \dots, \mathbf{z}_{T-1}$, where the latent $\mathbf{z}_t \in \mathbb{R}^{N \times D}$ of frame $t$ holds $N$ tokens of dimension $D$, and $\mathbf{a}_t \in \mathbb{R}^{K \times A}$ denotes the chunk of $K$ actions leading from frame $t$ to frame $t+1$.
Flow matching~\cite{lipman2022flow,liu2022flow} trains a network to transport Gaussian noise $\boldsymbol{\epsilon}_t$ to a latent $\mathbf{z}_t$ along the path
\begin{equation}
    \mathbf{z}_t^{\tau} = (1 - \tau)\,\mathbf{z}_t + \tau\,\boldsymbol{\epsilon}_t,
    \qquad
    \mathbf{v}_t = \boldsymbol{\epsilon}_t - \mathbf{z}_t,
    \label{eq:noise}
\end{equation}
where $\mathbf{z}_t^{\tau}$ is the noisy latent at noise level $\tau \in [0, 1]$, with $\tau = 1$ being Gaussian noise, and $\mathbf{v}_t$ is the target velocity.
We draw $\tau$ for latents from a shifted logit-normal distribution~\cite{esser2024scaling}.

Autoregressive video generation denoises each future latent along the path of \cref{eq:noise}, conditioned on the previously generated ones.
Such a model is typically trained with teacher forcing~\cite{zheng2026causalrcm}, where clean ground-truth latents stand in for the generated context.
We organize the tokens into blocks that are denoised together: block $0$ holds only the first latent, and each later block holds $F$ latent frames together with the action chunks leading into them, that is, the tokens of the $b$-th block are defined as $\{\mathbf{z}_t, \mathbf{a}_{t-1} \mid (b-1)F < t \leq bF\}$.
To train with teacher forcing in a single forward pass, we run the denoiser over two copies of each clip, a clean context stream with blocks $\mathcal{C}_b$ and a noisy stream with blocks $\mathcal{N}_b$.
Formally, letting $\mathcal{A}(\cdot)$ denote the set of blocks that a block attends to, the two streams follow the attention mask of \cref{fig:overall}(b):
\begin{equation}
    \mathcal{A}(\mathcal{C}_b) = \{\mathcal{C}_{i}\}_{i \leq b},
    \quad
    \mathcal{A}(\mathcal{N}_b) = \{\mathcal{C}_{i}\}_{i < b} \cup \{\mathcal{N}_b\},
    \label{eq:mask}
\end{equation}
where the clean stream holds latents and actions at $\tau = 0$.
A noisy block never reads its own clean copy, so the model cannot copy the clean answer, and it reads all earlier clean blocks rather than a short history.
Since \cref{eq:mask} is a plain attention mask over a doubled sequence, this layout carries over to any denoiser that accepts a block mask.

Following recent work on high-dimensional generation~\cite{li2026back}, the denoiser predicts the clean latent $\hat{\mathbf{z}}_t$ of each noisy frame in $\mathcal{N}_b$, and we convert the estimate to a velocity to define the objective
\begin{equation}
    \mathcal{L}_z = \mathbb{E}\,\big\| \hat{\mathbf{v}}_t - (\boldsymbol{\epsilon}_t - \mathbf{z}_t) \big\|_2^2,
    \quad
    \hat{\mathbf{v}}_t = \frac{\mathbf{z}_t^{\tau_t} - \hat{\mathbf{z}}_t}{\max(\tau_t, \tau_{\min})},
    \label{eq:loss}
\end{equation}
where $\tau_t$ is the noise level of frame $t$ and $\tau_{\min}$ keeps the conversion finite at low noise.

\begin{figure}[t]
    \centering
    \includegraphics[width=\linewidth]{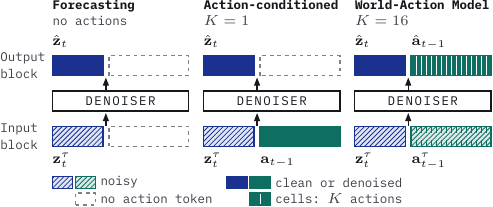}
    \caption{\textbf{Three cases of the unified framework.}
    We draw one noisy block per case; earlier clean blocks (\cref{eq:mask}) also hold clean actions where present.
    $K$ is the chunk length of the setting we evaluate, not part of the definition of the case.}
    \label{fig:framework}
\end{figure}

This formulation also provides a unified framework for world modeling, in which forecasting~\cite{porcher2026flow,kerssies2026deltatok}, action-conditioned world models~\cite{bar2025navigation,zhou2024dino,mur2026vjepa21,assran2025vjepa2}, and World-Action Models (WAMs) differ by whether action tokens are included in the input and output blocks.
A forecasting model has no action tokens, an action-conditioned world model takes clean actions as input without denoising them, and a WAM denoises them jointly with future latents (\cref{fig:framework}).
At test time, the sampler first runs the observed blocks at $\tau = 0$ to seed its KV cache, and then integrates each later block in order with Euler steps, attending to the earlier blocks as the noisy stream attends to the clean stream in training.

\subsection{End-to-end training with context-only gradient}
\label{sec:training}
While Eq.~(\ref{eq:loss}) assumes a fixed latent, once the encoder is trainable, its latents also define the velocity target.
We first discard the gradient through this target as in any regression objective, since an objective that is free to move its own target is minimized trivially.
The loss on a block then reaches the encoder through the two inputs of the denoiser: (1) \textit{the context frames that the block attends to} and (2) \textit{the noisy frames of the block itself}.
Formally, let $\mathcal{L}_b$ denote the term of $\mathcal{L}_z$ on the frames of block $b$ and $\mathcal{C}_{<b} = \{\mathcal{C}_i\}_{i<b}$ the clean blocks in $\mathcal{A}(\mathcal{N}_b)$.
The gradient that $\mathcal{L}_b$ sends to the encoder splits into two terms:
\begin{equation}
    \nabla_\theta \mathcal{L}_b =
    \underbrace{\gradterm{\mathcal{C}_{<b}}}_{\substack{\text{context frames}\\\text{\emph{predict the future}}}}
    + \underbrace{\blocked{\gradterm{\mathcal{N}_b}},}_{\substack{\text{noisy frames}\\\text{\emph{undo its own noise}}}}
    \label{eq:grad}
\end{equation}
where \paper removes the hatched term.

Each term asks something different of the encoder.
The context term updates the latents of earlier blocks so that block $b$ is denoised more accurately from them, that is, it asks a latent to make the future predictable.
The noisy-frame term, which covers every use of $\mathbf{z}_t^{\tau_t}$ including the conversion of \cref{eq:loss}, instead asks the latent of block $b$ to be easy to recover from its own noisy copy.
A latent that carries less information satisfies the noisy-frame term regardless of what the latent says about the future, and leaving this term open indeed collapses the latent (\cref{fig:rc_ablation}).

To train the encoder with the context term alone, we stop the gradient at the latents of the noisy stream: each noisy block $\mathcal{N}_b$ is built from $\mathtt{sg}(\mathbf{z}_t)$, where $\mathtt{sg}$ is the stop-gradient operator, while each clean block $\mathcal{C}_b$ keeps $\mathbf{z}_t$ with its gradient.
What remains is the context-only gradient: a latent is trained only by how well it helps denoise the blocks after it, at every horizon within the clip, which turns teacher-forcing diffusion into predictive coding over time, hence the name Denoising Predictive Coding.
In the case of a WAM, where actions are denoised jointly, the latent is also shaped by what the policy must do.

\paragraph{Slow target for manipulation}
We empirically found that for videos with little camera movement and motion, such as robot data, the context-only gradient prevents the collapse as intended but leaves the representation nearly static across the frames of a clip, which we analyze in the supplement.
To stabilize this \textit{temporal flattening}, we add a slow target encoder $\mathcal{E}_\xi$ as in other joint-embedding methods~\cite{grill2020byol,assran2023ijepa}, whose parameters follow $\xi \leftarrow d\,\xi + (1-d)\,\theta$ after each optimizer step.
Specifically, the latents and the velocity target of each noisy block $\mathcal{N}_b$ are computed with the slow encoder $\mathcal{E}_\xi$, while the latents $\mathbf{z}_t$ of each clean block $\mathcal{C}_b$ are still computed with the online encoder $\mathcal{E}_\theta$.

\paragraph{Training objective}
The training objective of \paper combines the denoising terms with the auxiliary term of the skip head defined in \cref{sec:architecture},
\begin{equation}
    \mathcal{L} = \lambda_z \mathcal{L}_z + \lambda_a \mathcal{L}_a + \lambda_s \mathcal{L}_\text{skip},
    \label{eq:total}
\end{equation}
where $\mathcal{L}_a$ is the flow-matching loss on the action chunks of a WAM, which denoises them jointly with the latents, and $\lambda_a = 0$ in the cases without action tokens in the output.
In a nutshell, \paper keeps the denoising loss and the sampler of the teacher-forcing recipe, and trains the encoder with only the context term of \cref{eq:grad}.

\subsection{Model architecture}
\label{sec:architecture}

\begin{figure}[t]
    \centering
    \includegraphics[width=\linewidth]{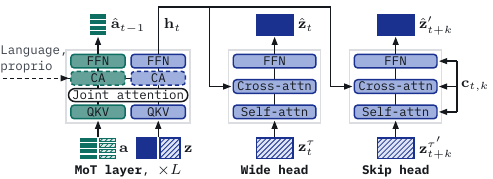}
    \caption{\textbf{Architecture.}
    In each MoT layer, the action and latent experts keep their own projections (QKV), cross-attention (CA, WAM setup only) and FFN, and share one joint attention.
    The wide head and the skip head (training only) decode noisy latents against the same backbone output $\mathbf{h}_t$, the skip head is also conditioned on $\mathbf{c}_{t,k}$.}
    \label{fig:arch}
\end{figure}

We describe the role of each module below (\cref{fig:arch}), and we refer readers to the supplement for the detail and the remaining hyperparameters.

\paragraph{Encoder}
Following recent world models that predict in the feature space of a frozen DINOv3~\cite{simeoni2025dinov3,lyu2026lda,porcher2026flow}, we initialize the encoder from the same backbone, but fine-tune it end-to-end with no additional module on top.
Specifically, each frame is encoded independently, its patch tokens are averaged over four intermediate layers of the backbone, and in multi-camera settings the tokens of all cameras are concatenated.
In the WAM setup, the encoded tokens are additionally mean-pooled over short groups of consecutive frames, with the first frame kept alone, so each latent frame summarizes a video segment at no parameter cost.

\paragraph{Mixture-of-Transformer (MoT) backbone}
Latents and actions differ in dimension, in scale, and in noise distribution.
To address this, we use a Mixture-of-Transformer backbone~\cite{liang2025mixture}, in which each modality owns a tower of per-modality parameters and the towers meet in one joint attention at every layer.
Specifically, each tower projects its tokens to queries, keys, and values and applies its own feed-forward network and noise-level modulation, and the joint attention runs over the interleaved sequence of both streams under \cref{eq:mask}.
Without action tokens, the forecasting case runs without the action tower.
In the WAM setup, a cross-attention to the language and proprioception tokens is added to each block, following the design of Wan~\cite{wan2025wan} and MM-DiT~\cite{esser2024scaling}.

\paragraph{Wide denoising head}
Since diffusion on high-dimensional latents requires a denoiser at least as wide as the latent dimension~\cite{zheng2025diffusion}, we attach a wide but shallow head to the backbone following RAE~\cite{zheng2025diffusion}, which reads the noisy latent directly as in the velocity decoder of DDT~\cite{wang2026ddt}.
Specifically, the head is a small transformer decoder that computes $\hat{\mathbf{z}}_t = \mathcal{D}_\psi(\mathbf{h}_t, \mathbf{z}_t^{\tau}, \tau_t)$. The raw noisy tokens $\mathbf{z}_t^{\tau}$ of frame $t$ serve as its queries, and $\mathbf{h}_t$, the backbone output for the same tokens, serves as the keys and values of the cross-attention. Adaptive layer normalization carries the noise level $\tau_t$.
Since $\mathbf{z}_t^{\tau}$ belongs to the noisy block $\mathcal{N}_b$, this direct input stays inside the removed noisy-frame term of \cref{eq:grad}.

\paragraph{Skip denoising head}
Block-by-block denoising reaches far horizons indirectly, through the attention of later blocks, so we also add a direct long-horizon target, along with conventional next-frame denoising objective~\cite{xu2026next}.
Specifically, a skip denoising head $\mathcal{D}'_{\psi'}$ that follows the architecture of the wide denoising head reads the backbone output $\mathbf{h}_t$ of an anchor frame $t$ and denoises the latent $k$ frames ahead, conditioned on $\mathbf{c}_{t,k}$, which encodes the frame offset and the actions 
between the anchor and target future frames:
\begin{equation}
    \hat{\mathbf{z}}'_{t+k} = \mathcal{D}'_{\psi'}\big(\mathbf{h}_t, \mathbf{z}_{t+k}^{\tau'}, \tau' + \mathbf{c}_{t,k}\big),
    \label{eq:skip}
\end{equation}
where $\tau' + \mathbf{c}_{t,k}$ adds the condition to the embedding of the noise level, and $\mathcal{L}_\text{skip}$ applies the form of \cref{eq:loss} to $\hat{\mathbf{z}}'_{t+k}$ with the target latent $\mathbf{z}_{t+k}$.
Because the noisy input and the target of the skip head are built as in the noisy blocks $\mathcal{N}_b$, its gradient reaches the encoder through the clean context of the blocks before the anchor, as in the context term of \cref{eq:grad}.
The condition matches what each setting knows about the gap: the offset $k$ in forecasting, the offset and the composed displacement of the actions in the action-conditioned world model, and the clean action chunks over the gap in the WAM setup.

\section{Experiment}
\label{sec:experiment}
\begin{figure}[t]
    \centering
    \includegraphics[width=\linewidth]{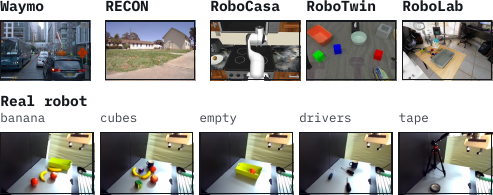}
    \caption{\textbf{Evaluation settings.} The initial frame of a clip or episode from Waymo~\cite{sun2020scalability}, RECON~\cite{shah2021rapid}, RoboCasa~\cite{nasiriany2024robocasa}, RoboTwin~\cite{chen2026robotwin}, RoboLab~\cite{yang2026robolab} and a real robot (five tasks).}
    \label{fig:task_intro}
\end{figure}

We evaluate \paper in the three settings it unifies (\cref{fig:task_intro}): forecasting (\cref{tab:waymo}), action-conditioned planning (\cref{tab:nav}), and manipulation with a WAM (\cref{tab:wam_sr}).
We ask whether end-to-end and stochastic training each improve a world model and which design choices prevent collapsing (\cref{fig:rc_ablation}).
Also, we compare the resulting WAM, pretrained at scale, with recent VLAs and WAMs (\cref{tab:wam_sr}).

\subsection{Experiment setup}

\paragraph{Forecasting}
On Waymo~\cite{sun2020scalability}, the model forecasts 12 future frames from 4 context frames, and a Plain-DETR head~\cite{lin2023detr} detects objects in the forecast latents.
We report the AP of large objects (AP$_L$): a stochastic model samples 16 futures per clip and its best one is scored, written AP$_L(16)$, while a deterministic model commits a single future.

\paragraph{Action-conditioned planning}
On RECON~\cite{shah2021rapid}, the model plans a trajectory toward a goal image with the CEM planner~\cite{de2005cem} and protocol of NWM~\cite{bar2025navigation}, scoring each candidate by the distance between its predicted latent and the latent of the goal.
In both settings, we compare against our reproductions of FlowWM~\cite{porcher2026flow} and NWM, which train a stochastic predictor on a frozen encoder.

\paragraph{Manipulation with WAM}
For the ablations, \paperwam is trained on RoboCasa~\cite{nasiriany2024robocasa} alone.
For the comparison with VLAs and WAMs, it is pretrained from scratch on 4,500 hours of multi-robot data~\cite{bu2025agibot,wu2025robocoin,nasiriany2026robocasa365,khazatsky2024droid,oneill2024open,mandlekar2023mimicgen} and then fine-tuned for each benchmark: RoboCasa-365~\cite{nasiriany2026robocasa365}, RoboTwin~\cite{chen2026robotwin}, and RoboLab~\cite{yang2026robolab}, whose policies are trained on DROID~\cite{khazatsky2024droid}.
The results of the baselines are taken from the leaderboard of each benchmark or from their papers.

\paragraph{Real-robot setup}
We further evaluate \paperwam on a Franka FR3 with a DROID-like setup~\cite{khazatsky2024droid} of three cameras, two exterior and one on the wrist.
We collect 20 teleoperated demonstrations for each of five tasks (\cref{fig:task_intro}) and fine-tune \paperwam, $\pi_{0.5}$~\cite{black2025pi05}, and Cosmos3-Edge~\cite{agarwal2026cosmos} on them for 10 epochs, each from its checkpoint trained on DROID.
Each policy is evaluated over 10 rollouts per task.
We provide the details for the real-robot experiments and their rubrics in the supplementary material.

\paragraph{Implementation details}
All encoders are initialized from DINOv3~\cite{simeoni2025dinov3}.
The forecasting and planning models have 353M and 479M parameters in total and are trained for 36k and 72k steps, respectively.
For the ablations, \paperwam has 1.1B parameters and is trained for 200k steps.
The pretrained \paperwam has 1.5B parameters.
It is pretrained for 660k steps and then fine-tuned for 200k steps on RoboCasa-365 and on DROID, and for 10k and 125k steps on the clean and the full RoboTwin data.
We refer readers to the supplementary material for the detailed model architecture, dataset filtering and construction, and training hyperparameters.

\subsection{Forecasting and planning}

\begin{table}[t]
    \centering
    \caption{\textbf{Forecasting on Waymo.} AP$_L$ (\%, higher is better) is the COCO~\cite{lin2014microsoft} AP of large objects that a Plain-DETR head~\cite{lin2023detr} detects in the 12 future frames forecast from 4 context frames.
    AP$_L(\text{Oracle})$ applies the same head to the encoded ground-truth future frames.
    \textbf{Planning on RECON.} Absolute trajectory error (ATE) and relative pose error (RPE)~\cite{sturm2012evaluating} of the planned trajectory, lower is better,
    with the CEM planner~\cite{de2005cem} and protocol of NWM~\cite{bar2025navigation}.
    $^\dagger$Our reproduction of FlowWM~\cite{porcher2026flow} and NWM~\cite{bar2025navigation}.}
    \label{tab:waymo}\label{tab:nav}
    \footnotesize
    \setlength{\tabcolsep}{2.2pt}
    \begin{tabular}{l|cc|cc|cc}
        \toprule
        & & & \multicolumn{2}{c}{Waymo~\cite{sun2020scalability}} & \multicolumn{2}{|c}{RECON~\cite{shah2021rapid}} \\
        \cmidrule(lr){4-5}\cmidrule(lr){6-7}
        Method & Sto. & e2e & AP$_{L}(16)$ $\uparrow$ & AP$_{L}(\text{Oracle})$ $\uparrow$ & ATE $\downarrow$ & RPE $\downarrow$ \\
        \midrule
        \rowcolor{gray!30}FlowWM$^\dagger$~\cite{porcher2026flow} & \cmark & \xmark & 17.72 & 56.91 & -- & -- \\
        \rowcolor{gray!30}NWM$^\dagger$~\cite{bar2025navigation} & \cmark & \xmark & -- & -- & 1.247 & 0.350 \\
        \midrule
        Frozen, det.     & \xmark & \xmark & 15.48 & 56.91 & 1.255 & 0.352 \\
        End-to-end, det. & \xmark & \cmark & 17.17 & 57.02 & 1.211 & 0.347 \\
        Frozen, sto.     & \cmark & \xmark & 18.15 & 56.91 & 1.257 & 0.351 \\
        \rowcolor{oursrow}
        \paper           & \cmark & \cmark & \textbf{19.87} & \textbf{57.98} & \textbf{1.164} & \textbf{0.340} \\
        \bottomrule
    \end{tabular}
\end{table}

\paragraph{Forecasting on Waymo}
\cref{tab:waymo} crosses the two properties that \paper combines, an encoder trained end to end and a stochastic objective on the latent, over four variants that share the architecture and the skip head.
On Waymo, training the encoder end to end improves both metrics under either objective, and with the stochastic objective AP$_L(16)$ rises from 18.15 to 19.87.
Notably, the oracle AP$_L$, which scores the encoded ground-truth frames and thus does not depend on the predictor, also rises from 56.91 to 57.98, suggesting that our predictive coding framework learns not only a strong predictor but also a representation that captures the abstract, semantic structure of the data.
Predicting a distribution in turn improves over regressing a single future, raising AP$_L$ from 17.17 to 19.87 with an end-to-end encoder.

\paragraph{Planning on RECON}
End-to-end training likewise lowers both ATE and RPE under either objective, and with the stochastic objective ATE falls from 1.257 to 1.164.
Here the stochastic objective helps most when the encoder is trained: it lowers ATE from 1.211 to 1.164 with an end-to-end encoder, whereas the two objectives plan equally well on a frozen encoder.
As a result, \paper outperforms our reproductions of FlowWM~\cite{porcher2026flow} and NWM~\cite{bar2025navigation} on their respective benchmarks.

\newsavebox{\wamsrRC}\newsavebox{\wamsrRT}\newsavebox{\wamsrRL}
\begin{table*}[t]
    \centering
    \captionsetup[subtable]{position=top, skip=3pt}
    \caption{\textbf{Comparison with VLAs and WAMs on manipulation benchmarks.} {Success rate (\%, higher is better) of \paperwam, pretrained on multi-robot data and fine-tuned for each benchmark, against the VLAs and WAMs reported on that benchmark. Param is the total number of parameters. (a) Atomic, Comp.-S and Comp.-U are the atomic, composite-seen and composite-unseen splits, and Total pools all episodes. (b) Models are fine-tuned on clean scenes only (C$\to$) or on clean and randomized scenes (Full), and evaluated on clean (C) or randomized (R) scenes. (c) Easy, Moderate and Complex are the difficulty tiers.}}
    \label{tab:wam_sr}
    \footnotesize
    \setlength{\tabcolsep}{3pt}
    \sbox{\wamsrRC}{\begin{tabular}[t]{lc|cccc}
        \toprule
        Model & Param & Total & Atomic & Comp.-S & Comp.-U \\
        \midrule
        \rowcolor{gray!30} \multicolumn{6}{l}{\textit{VLA}} \\ 
        RLDX-1~\cite{kim2026rldx}  & 6.9B & 36.0 & 67.6 & 27.9 & 8.5 \\ 
        Xiaomi-Robotics-1~\cite{team2026xiaomi}  & 5.1B & 57.4 & 80.2 & 57.1 & 32.1 \\\midrule
        \addlinespace[2pt]
        \rowcolor{gray!30} \multicolumn{6}{l}{\textit{WAM}} \\ 
        ABot-M0.5~\cite{chen2026abot}   & 5B & 40.3 & 75.6 & 37.7 & 3.3 \\
        PatchWAM~\cite{wang2026action}    & 4B & 47.6 & 78.7 & 46.4 & 13.8 \\
        ProWAM~\cite{zhang2026prowam}      & 5B & 48.1 & 76.0 & 46.5 & 18.2 \\
        \midrule
        \rowcolor{oursrow}
        \paperwam      & 1.5B &{47.6} &{82.8} &{45.4} &{10.4} \\
        \bottomrule
    \end{tabular}}%
    \sbox{\wamsrRT}{\begin{tabular}[t]{lc|cc|cc}
        \toprule
        Model & Param & C$\to$C & C$\to$R & Full-C & Full-R \\
        \midrule
        \rowcolor{gray!30} \multicolumn{6}{l}{\textit{VLA}} \\ 
        $\pi_0$~\cite{black2025pi0}     & 3.3B & 46.4 & 16.3 & 65.9 & 58.4 \\
        $\pi_{0.5}$~\cite{black2025pi05} & 3.3B & 70.7 & 46.0 & 82.7 & 76.8 \\\midrule
        \addlinespace[2pt]
        \rowcolor{gray!30} \multicolumn{6}{l}{\textit{WAM}} \\ 
        OpenWAM~\cite{wang2026openwam}     & 7B & 89.4 & 48.7 & 93.7 & 93.5 \\
        Motus~\cite{bi2026motus}       & 8B & -- & -- & 88.7 & 87.0 \\
        Lingbot-VA~\cite{li2026causal} & 5.3B & -- & -- & 92.9 & 91.6  \\
        \midrule
        \rowcolor{oursrow}
        \paperwam      & 1.5B &{88.3} &{46.3} & 92.9 & 92.0 \\
        \bottomrule
    \end{tabular}}%
    \sbox{\wamsrRL}{\begin{tabular}[t]{lc|cccc}
        \toprule
        Model & Param & Total & Easy & Moderate & Complex \\
        \midrule
        \rowcolor{gray!30} \multicolumn{6}{l}{\textit{VLA}} \\
        $\pi_{0}$-FAST~\cite{pertsch2025fast}   & 3B & 15.5 & 20.2 & 13.3 & 2.9 \\
        $\pi_{0.5}$~\cite{black2025pi05}   & 3.3B & 28.0 & 29.7 & 31.5 & 13.5 \\
        GR00T N1.6~\cite{bjorck2025gr00t}    & 3.3B & 7.2 & 8.8 & 7.9 & 0.0 \\ \midrule
        \addlinespace[2pt]
        \rowcolor{gray!30} \multicolumn{6}{l}{\textit{WAM}} \\ 
        DreamZero~\cite{ye2026world}     & 14B & 25.7 & 26.1 & 30.0 & 14.1 \\
        Cosmos3-Edge~\cite{agarwal2026cosmos}  & 3.9B & 22.9 & 25.6 & 23.3 & 11.8 \\
        \midrule
        \rowcolor{oursrow}
        \paperwam        & 1.5B &{24.7} &{22.8} &{29.7} &{20.0} \\
        \bottomrule
    \end{tabular}}%
    \edef\wamsrSum{\number\dimexpr\wd\wamsrRC+\wd\wamsrRT+\wd\wamsrRL\relax}%
    \edef\wamsrAvail{\number\dimexpr\linewidth-24pt\relax}%
    \newcommand{\wamsrfit}[1]{\resizebox{\dimexpr\wd#1*\wamsrAvail/\wamsrSum\relax}{!}{\usebox{#1}}}%
    \subcaptionbox{RoboCasa-365~\cite{nasiriany2026robocasa365}\label{tab:wam_sr_robocasa}}{\wamsrfit{\wamsrRC}}\hfill
    \subcaptionbox{RoboTwin~\cite{chen2026robotwin}\label{tab:wam_sr_robotwin}}{\wamsrfit{\wamsrRT}}\hfill
    \subcaptionbox{RoboLab~\cite{yang2026robolab}\label{tab:wam_sr_robolab}}{\wamsrfit{\wamsrRL}}
\end{table*}

\subsection{Ablation and analysis}

\begin{figure}[t]
    \centering
    \includegraphics[width=\linewidth]{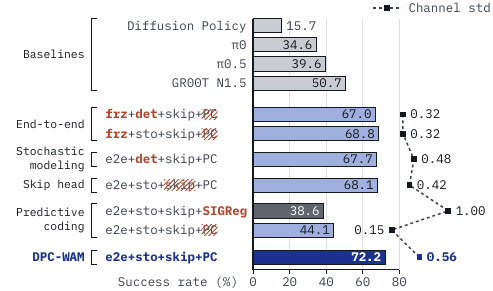}
    \caption{\textbf{Design choices of \paperwam and comparison on RoboCasa.} Success rate (\%, bars) and channel std of the encoder (dashed line, with its value at each marker). Each group tests one contribution: its rows write the components of \paperwam, with a removed component hatched in red and a replacement written in red. Channel std is the standard deviation of each channel of the $\ell_2$-normalized latent, averaged over the $D$ channels and scaled by $\sqrt{D}$; it falls as the latent collapses onto a few channels~\cite{chen2021exploring}. 
    }
    \label{fig:rc_ablation}
\end{figure}

\paragraph{Ablation setup}
\cref{fig:rc_ablation} ablates the design choices of \paperwam on RoboCasa~\cite{nasiriany2024robocasa}, on our harness over the 18 atomic-seen tasks with 50 episodes per task on the same scenes for every variant, while the baselines, Diffusion Policy~\cite{chi2023diffusionpolicy}, $\pi_0$~\cite{black2025pi0}, $\pi_{0.5}$~\cite{black2025pi05} and GR00T N1.5~\cite{bjorck2025gr00t}, take their atomic-seen success rates from the official leaderboard.
Each label lists the components of a model: an end-to-end (\texttt{e2e}) or frozen (\texttt{frz}) encoder, a stochastic (\texttt{sto}) or regression (\texttt{det}) objective on the latent, the skip head (\texttt{skip}), and predictive-coding training (\texttt{PC}, \cref{sec:training}), which is the context-only gradient with the slow target encoder that manipulation uses.
When the regression objective is combined with predictive-coding training, the noisy stream holds a sequence of learnable query tokens instead of the noised copy of the latents.
To tell whether an encoder has collapsed, we report the standard deviation of each channel of the $\ell_2$-normalized latent, as in SimSiam~\cite{chen2021exploring}, averaged over the $D$ channels and multiplied by $\sqrt{D}$.
This value is 1 when the variance of the latent is spread evenly over its channels, and it falls toward 0 as the latent collapses onto a few channels.

\paragraph{Contribution of each design choice}
The results in \cref{fig:rc_ablation} demonstrate that each of our design choices, \texttt{e2e}, \texttt{sto}, \texttt{skip}, and \texttt{PC}, improves the success rate, and that \texttt{PC} prevents collapse.
First, training the encoder end to end improves over keeping the DINOv3 encoder frozen, from 68.8\% to 72.2\%, and it raises the channel std from 0.32 to 0.56, so the trained encoder uses its channels more evenly than the encoder it starts from.
Second, the stochastic objective improves over regression with either encoder, from 67.7\% to 72.2\% when the encoder is trained and from 67.0\% to 68.8\% when it is frozen.
Third, the skip head adds a further gain, from 68.1\% to 72.2\%.

\paragraph{Predictive coding prevents collapse}
\texttt{PC} is what makes end-to-end training possible: without it, the success rate falls to 44.1\% and the channel std to 0.15, below that of the frozen encoder, so the unfrozen encoder has collapsed onto a few channels.
Notably, replacing \texttt{PC} with SIGReg~\cite{balestriero2025lejepa} spreads the latent evenly, with a channel std of 1.00, but at the cost of the lowest success rate among our variants, 38.6\%, showing that regularizing only the marginal distribution of the latent removes the information it carries about the observation.

\begin{figure}[t]
    \centering
    \includegraphics[width=\linewidth]{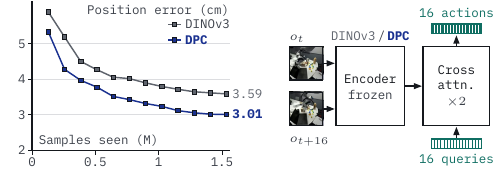}
    \caption{\textbf{Action probing.} Left: position error (cm, lower is better) of a 4.8M-parameter action probe on held-out DROID~\cite{khazatsky2024droid} episodes, against training samples seen (M). Right: in the probe, 16 learned queries cross-attend to the frozen encoder features of two frames 16 steps apart and regress the 16 actions between them. DINOv3 (gray) initializes the \paper encoder (blue).}
    \label{fig:action_probe}
\end{figure}

\begin{figure}[t]
    \centering
    \includegraphics[width=\linewidth]{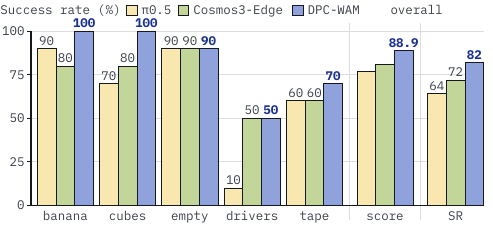}
    \caption{\textbf{Real-robot results.} Success rate per task and over all rollouts, and the average score (graded by predefined per-task rubrics; a success scores 100), of $\pi_{0.5}$~\cite{black2025pi05}, Cosmos3-Edge~\cite{agarwal2026cosmos} and \paperwam on a Franka FR3, with 10 rollouts per task and policy. Tasks: bananas to a bin (banana), stack cubes (cubes), empty a bin (empty), screwdrivers to a cup (drivers) and hang a tape (tape).}
    \label{fig:real_robot}
\end{figure}

\begin{figure*}[t]
    \centering
    \includegraphics[width=\linewidth]{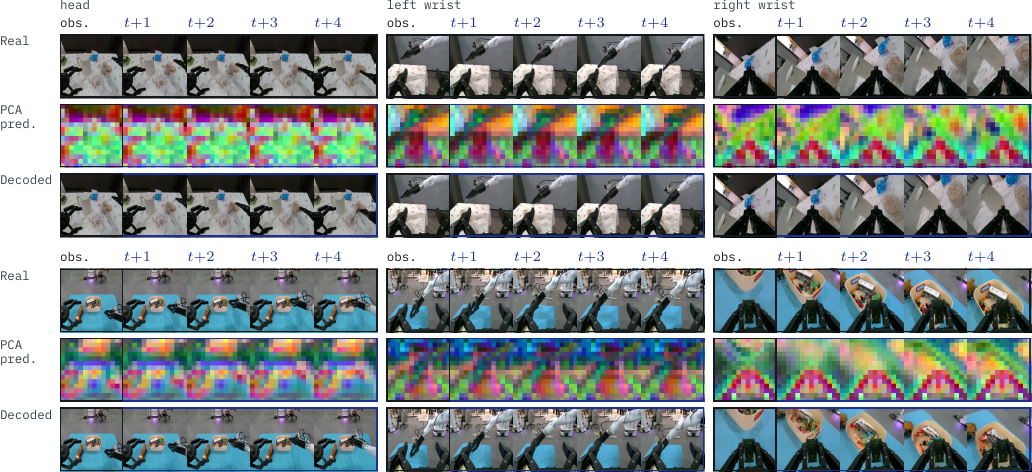}
    \caption{\textbf{Imagined futures.} Two held-out AgiBot~\cite{bu2025agibot} clips, seen by the head and both wrist cameras. From the observed latent (obs.) and the recorded actions, \paperwam predicts four future latents ($t{+}1$ to $t{+}4$) of all three views. Rows: real frames, PCA of the predicted latents, and the predicted latents decoded by a separately trained pixel decoder. PCA shows the first three principal components as RGB. 
    }
    \label{fig:qual_latent_decoding}
\end{figure*}

\paragraph{End-to-end training makes the encoder aware of dynamics}
If the world-model objective shapes the encoder around how a scene changes, the action that connects two frames should be easier to read out of its features.
We test this with an action probe on DROID~\cite{khazatsky2024droid}: a small cross-attention head reads the frozen features of two frames 16 steps apart and regresses the actions between them, once on the encoder of \paperwam and once on DINOv3, from which that encoder is initialized (\cref{fig:action_probe}).
On held-out episodes, the end-effector positions predicted from \paperwam features lie on average 3.01\,cm from the true ones over the 16 actions, against 3.59\,cm from DINOv3 features, and the error stays lower at every evaluation during training.
Since the two encoders share their initialization and the probe sees the same frames, the gap is what end-to-end world-model training adds to the encoder: its features are more aware of dynamics, so the action between two frames is recovered more accurately.

\subsection{DPC-WAM}

\paragraph{Comparison with VLAs and WAMs}
\cref{tab:wam_sr} compares the pretrained \paperwam with recent VLAs and WAMs on three simulation benchmarks, where its 1.5B parameters make it the smallest model in every comparison.
On RoboCasa-365~\cite{nasiriany2026robocasa365}, a benchmark on a single-arm robot with a mobile base, \paperwam achieves a success rate of 82.8\% on atomic tasks, even outperforming Xiaomi-Robotics-1~\cite{team2026xiaomi}, and its total of 47.6\% is on par with the 5B-parameter ProWAM~\cite{zhang2026prowam} at 48.1\%.
On RoboTwin~\cite{chen2026robotwin}, a bimanual benchmark, \paperwam matches Lingbot-VA~\cite{li2026causal} and stays close to the 7B-parameter OpenWAM~\cite{wang2026openwam}, with 92.9\% against 93.7\% on clean scenes and 92.0\% against 93.5\% on randomized scenes after full fine-tuning.
On RoboLab~\cite{yang2026robolab}, a simulation benchmark designed for policies fine-tuned on DROID~\cite{khazatsky2024droid}, \paperwam is comparable to the 14B-parameter DreamZero~\cite{ye2026world} in total, 24.7\% against 25.7\%, and achieves a success rate of 20.0\% on complex tasks, outperforming $\pi_{0.5}$~\cite{black2025pi05}, DreamZero, and Cosmos3-Edge~\cite{agarwal2026cosmos}.
Note that, unlike the baselines, \paperwam is trained from scratch, since it predicts in a new representation space that is shaped end to end together with the predictor.
It nevertheless performs comparably to them even without a pretrained multimodal LLM or video generator.

\paragraph{Real-robot evaluation}
The comparison holds on a real robot (\cref{fig:real_robot}).
In the five tasks, two bananas go into a bin and two cubes are stacked among distractor objects, a box is emptied onto the table, three screwdrivers go into a cup, and a roll of tape is hung on the handle of a tripod.
Over 50 rollouts on five tasks, \paperwam succeeds in 82.0\% of them, against 72.0\% for Cosmos3-Edge~\cite{agarwal2026cosmos} and 64.0\% for $\pi_{0.5}$~\cite{black2025pi05}, and it attains the highest average score, 88.9.
\paperwam also matches or exceeds both baselines on every task, with the largest margin over $\pi_{0.5}$ on the screwdriver task, the hardest task for every policy.

\paragraph{Imagined futures}
To visualize what \paperwam predicts, we train a video diffusion decoder that renders its latents as pixels.
The decoder is a DiT~\cite{peebles2023scalable} with 0.65B parameters, trained with rectified flow~\cite{liu2022flow,lipman2022flow} in the latent space of the Wan2.2 VAE~\cite{wan2025wan} for 200k steps, and it is conditioned on the latent of the frozen \paperwam encoder, which is concatenated with the noisy input at each spatial position.
In \cref{fig:qual_latent_decoding}, from one observed latent and the recorded actions, \paperwam autoregressively rolls out future latents, and the decoder renders the latents as video.
The decoded frames follow the real ones, and the motion of the arm stays consistent across the three views, although no pixel loss shapes the encoder or the world model: the latent learned by prediction alone retains the scene's structure and dynamics.

\section{Conclusion}
\label{sec:conclusion}
We presented Denoising Predictive Coding (\paper), which trains the encoder of a video generative world model end to end by predicting the future, as in a JEPA.
Its context-only gradient lets the denoising loss reach the encoder only through the clean context of earlier frames, which prevents collapse without a new loss.
\paper improves forecasting and planning over a frozen encoder, and \paperwam achieves results comparable to recent VLAs and WAMs with far fewer parameters.

\section*{Acknowledgments}
We thank John Nguyen for helpful comments and guidance.

\clearpage
\setcounter{page}{1}
\maketitlesupplementary

\setcounter{section}{0}
\renewcommand{\thesection}{\Alph{section}}
\renewcommand{\theHsection}{suppl.\Alph{section}}

\renewcommand{\dblfloatpagefraction}{0.55}
\renewcommand{\floatpagefraction}{0.55}

\noindent This supplementary material is organized as follows.
\begin{itemize}
    \item \cref{sec:suppl_ext_ablation} extends the ablations of the main paper with the gradient paths and the slow target, further design choices, and the effect of pretraining.
    \item \cref{sec:suppl_stochastic} compares stochastic and deterministic prediction in simulated worlds with uncertain futures.
    \item \cref{sec:suppl_planning} uses the futures imagined by \paperwam for goal-guided planning.
    \item \cref{sec:suppl_details} gives the experimental details: the real-robot results, the model instantiations and training hyperparameters, the pretraining data, the forecasting and planning protocols, and the simulation benchmarks.
    \item \cref{sec:suppl_qualitative} shows more qualitative results: predicted latents in forecasting and planning, imagined futures, and real-robot rollouts.
    \item \cref{sec:suppl_extended} extends the comparison to all entries with public weights on each benchmark.
\end{itemize}

\section{Extended ablation}
\label{sec:suppl_ext_ablation}

\subsection{Gradient paths and the slow target}
\label{sec:suppl_gradient}

\subsubsection{Which gradient reaches the encoder}
\label{sec:suppl_gradient_paths}
\begin{figure}[h!]
    \centering
    \includegraphics[width=\linewidth]{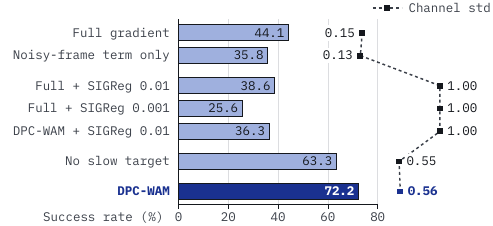}
    \caption{\textbf{Gradient paths, regularizer, and slow target.} Success rate (\%, bars) on the atomic-seen tasks of RoboCasa and channel std of the encoder (squares), as in \cref{fig:rc_ablation}. \emph{Full} opens both gradient terms of \cref{eq:grad}, and \emph{noisy-frame term only} closes the context term instead.}
    \label{fig:suppl_ablation}
\end{figure}

\cref{fig:suppl_ablation} opens and closes the two gradient terms of \cref{eq:grad} in the RoboCasa setting of \cref{fig:rc_ablation}, and compares each variant with \paperwam.

\paragraph{Learning through noisy frames} Opening the noisy-frame term collapses the encoder, with or without the context term.
With both terms open, the success rate falls from 72.2\% to 44.1\% and the channel std to 0.15, as in \cref{fig:rc_ablation}, and with the noisy-frame term alone they fall further, to 35.8\% and 0.13.
The collapse therefore comes from the term that asks a latent to be easy to recover from its own noisy copy, and the context term does not cause it.

\smallbreakparagraph{Can we prevent the collapse with a regularizer?} A regularizer does not replace closing the gradient term on noisy frames.
SIGReg~\cite{balestriero2025lejepa} brings the channel std of the full-gradient model back to 1.00 at either weight, but the success rate stays at 38.6\% with a weight of 0.01 and at 25.6\% with 0.001, both below the 44.1\% of the collapsed model.
Added to \paperwam, which does not collapse in the first place, the same regularizer lowers the success rate from 72.2\% to 36.3\%, so the loss comes from the regularizer itself.

\subsubsection{Temporal flattening without the slow target}
\label{sec:suppl_temporal_flattening}
\begin{figure}[h!]
    \centering
    \includegraphics[width=\linewidth]{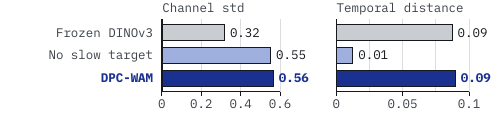}
    \caption{\textbf{Temporal flattening without the slow target.} Channel std and temporal distance of the encoder on RoboCasa, where the temporal distance is $1 - \mathbb{E}_{n,\, t \neq t'}\!\left[\cos\!\left(\mathbf{z}_{t,n}, \mathbf{z}_{t',n}\right)\right]$ for the $n$-th tokens $\mathbf{z}_{t,n}$ and $\mathbf{z}_{t',n}$ of two frames of a clip. Without the slow target the channel std stays healthy, while the latent becomes nearly static within a clip.}
    \label{fig:suppl_temporal}
\end{figure}

A healthy channel std does not guarantee a healthy representation over time.
We measure the latter with a \emph{temporal distance}: one minus the cosine similarity between a token and the token at the same position in another frame of the same clip, which is zero when the latent is static within a clip.
\cref{fig:suppl_temporal} compares it with the channel std for the frozen encoder, \paperwam, and \paperwam trained without the slow target.

Without the slow target, the channel std is 0.55, close to the 0.56 of \paperwam, but the temporal distance falls to 0.01, far below the 0.09 of the frozen DINOv3 encoder: the context-only gradient keeps the channels in use, while the latent barely changes over the frames of a clip.
This is the temporal flattening of \cref{sec:training}, and \cref{fig:suppl_enc_pca} shows it qualitatively on a clip.
The slow target brings the temporal distance back to 0.09, and the success rate rises with it, from 63.3\% to 72.2\% (\cref{fig:suppl_ablation}).

\subsubsection{PCA maps of the encoder latents}
\label{sec:suppl_enc_init}
\begin{figure}[h!]
    \centering
    \includegraphics[width=\linewidth]{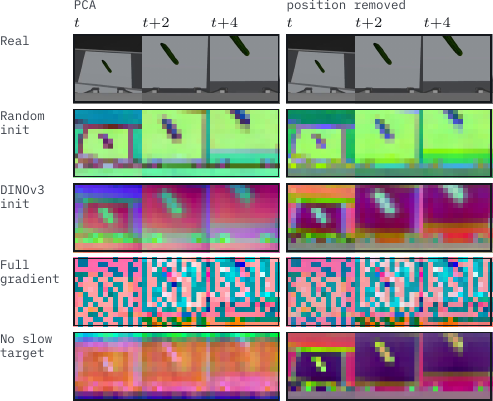}
    \caption{\textbf{PCA maps of the encoder latents.} One held-out wrist-camera clip of RoboCasa, encoded by four variants of \paperwam. Left: the first three principal components as RGB. Right: the same after removing each position's mean token.}
    \label{fig:suppl_enc_pca}
\end{figure}

\cref{fig:suppl_enc_pca} shows the latents of four encoders on the same held-out RoboCasa clip, all of them rows of \cref{fig:suppl_ablation,fig:suppl_design}: the encoder trained from random initialization, its twin initialized from DINOv3, and two variants of \cref{sec:suppl_gradient_paths,sec:suppl_temporal_flattening}, one trained with the full gradient and one without the slow target.
For each encoder we fit a PCA on the tokens of the validation clips of its run and show the first three components as RGB, once directly and once after subtracting from every token the mean token of its position, which removes the part of the latent that correlates with the spatial position of the token within the frame.

Trained from random initialization, the encoder separates the object from the shelf and follows it as the camera moves, as the DINOv3-initialized encoder does: latent prediction alone is enough to learn visual features without collapse, even from scratch.
With the full gradient, the map is a patch pattern unrelated to the image in both views, so the latent has collapsed.
Without the slow target, the plain map is dominated by a pattern that stays the same within clip, with the object only faintly visible; the object appears clearly once the position means are removed.
This latent has not collapsed, but its content is buried under a static component, which is the temporal flattening measured in \cref{sec:suppl_temporal_flattening}.

\subsection{Further design choices}
\label{sec:suppl_ablation}
\begin{figure}[h!]
    \centering
    \includegraphics[width=\linewidth]{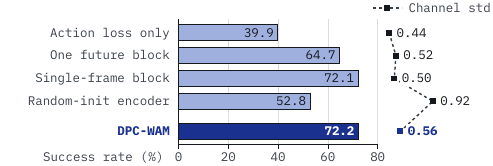}
    \caption{\textbf{Further design choices.} Success rate (\%, bars) on the atomic-seen tasks of RoboCasa and channel std of the encoder (squares) for variants of \paperwam.}
    \label{fig:suppl_design}
\end{figure}

\cref{fig:suppl_design} compares further design choices with \paperwam in the same setting.

\paragraph{Behavior cloning}
This variant keeps the encoder and the denoiser of \paperwam and trains them end to end with the action loss alone, so no latent is predicted.
Its encoder does not collapse, with a channel std of 0.44, but its success rate is 39.9\% against 72.2\% for \paperwam.
This ablation shows the effectiveness of the world modeling objective, as demonstrated in recent WAMs~\cite{ye2026world,li2026causal}.

\paragraph{Myopic prediction}
This variant is trained on the first latent and a single future block, so its encoder only learns through one horizon instead of every horizon within the clip. This variant, named as a myopic prediction, reaches 64.7\%.

\paragraph{Block size}
\paperwam denoises two latent frames per block (\cref{tab:settings}).
With a single frame per block, it reaches 72.1\%, so the training is not sensitive to the block size.

\paragraph{Encoder initialization}
Every variant above starts its encoder from DINOv3.
From a random initialization, the encoder does not collapse, with a channel std of 0.92, and the model reaches 52.8\%: \paper can train an encoder from scratch (\cref{fig:suppl_enc_pca}), while the DINOv3 initialization still helps.
We expect that learning from scratch will require far more compute and training data, which we leave for future work.

\subsection{Effect of pretraining}
\label{sec:suppl_pretrain}

\cref{tab:suppl_scratch} trains \paperwam on the data of each benchmark alone, with the recipe of the fine-tuned model and without the multi-robot pretraining; only the image encoder keeps its DINOv3 initialization.

\begin{table*}[t]
    \centering
    \caption{\textbf{Effect of pretraining.} Success rate (\%) of \paperwam trained on each benchmark from scratch against the same recipe started from the pretrained model. RoboTwin is evaluated with 10 trials per task, so its pretrained rows differ slightly from \cref{tab:wam_sr}; with the randomized demonstrations in training (\emph{Clean + Rand.}), the randomized scenes are in distribution.}
    \label{tab:suppl_scratch}
    \footnotesize
    \resizebox{\linewidth}{!}{%
    \begin{tabular}{l|ccc|cc|cc|cccc}
        \toprule
         & \multicolumn{3}{c|}{RoboCasa-365} & \multicolumn{2}{c|}{RoboTwin, Clean} & \multicolumn{2}{c|}{RoboTwin, Clean + Rand.} & \multicolumn{4}{c}{RoboLab} \\
        Init. & Atomic & Comp.-seen & Comp.-unseen & Easy & Hard & Easy & Hard & Total & Simple & Moderate & Complex \\
        \midrule
        From scratch & 76.8 & 29.2 & 6.2 & 76.2 & 4.4 & 88.8 & 90.0 & 13.3 & 13.6 & 16.9 & 4.1 \\
        \rowcolor{oursrow}
        Pretrained   & \textbf{82.8} & \textbf{45.4} & \textbf{10.4} & \textbf{90.2} & \textbf{46.8} & \textbf{92.2} & \textbf{91.8} & \textbf{24.7} & \textbf{22.8} & \textbf{29.7} & \textbf{20.0} \\
        \bottomrule
    \end{tabular}}
\end{table*}
Pretraining improves every column of \cref{tab:suppl_scratch}.
The gain is most evident where the evaluation leaves the fine-tuning distribution: on RoboTwin Hard with clean demonstrations only, the model trained from scratch almost never succeeds, and once the randomized demonstrations are in the training data, the gap narrows to a few points.
The gain is also large where the task needs composition of multiple atomic subtasks or long-horizon tasks, as on the composite tasks of RoboCasa and the complex tasks of RoboLab.

\section{Stochastic prediction under uncertainty}
\label{sec:suppl_stochastic}
In the real world, an agent rarely observes enough to determine what happens next, so several futures remain possible from the same observation (\cref{sec:intro}).
A deterministic predictor returns a single future for each context, which at best matches one of the possible futures and, under regression, drifts toward their average.
A stochastic world model instead draws samples, each of which can follow a different future.
We examine this difference in a simulated setting where every possible future of a context can be enumerated.

\begin{figure}[h!]
    \centering
    \includegraphics[width=0.95\linewidth]{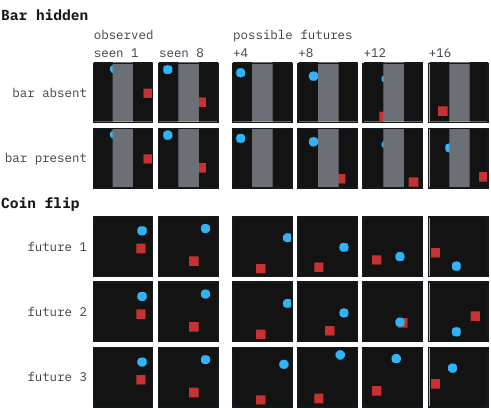}
    \caption{\textbf{Two sources of uncertainty.} One context per world with its possible futures. In \emph{Bar hidden}, a gray panel hides whether a reflecting bar is there. In \emph{Coin flip}, each wall contact has two outcomes.}
    \label{fig:suppl_bb_worlds}
\end{figure}

\paragraph{Setting}
We render videos of two shapes bouncing in a box and study two sources of uncertainty (\cref{fig:suppl_bb_worlds}).
In \emph{Coin flip}, inspired by the synthetic environment proposed in FlowWM~\cite{porcher2026flow}, the environment itself is stochastic: at each wall contact, a shape is either mirrored or sent straight back with equal probability.
In \emph{Bar hidden}, the environment is deterministic but partially observable: a bar that reflects the shapes is either present or absent throughout a clip, and a panel hides it together with the contact.
In each world, we train the forecasting model of \paper to predict 16 frames from 8 observed ones, once with its stochastic objective and once with regression on the latent, where the two models differ in this objective alone.
A small head trained on the frozen encoder reads the position of each shape from a predicted latent, and we measure the distance from each possible future to its nearest prediction, where the stochastic model draws 8 samples and regression gives one.

\begin{figure}[h!]
    \centering
    \includegraphics[width=\linewidth]{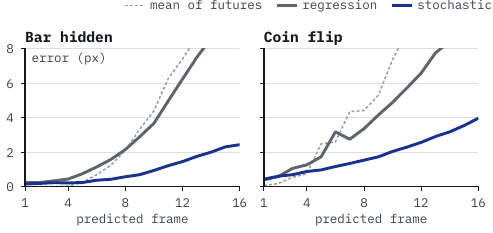}
    \caption{\textbf{Error of each possible future to its nearest prediction, over the predicted frames.} The dashed line predicts the mean of the possible futures.}
    \label{fig:suppl_bb_curves}
\end{figure}

\paragraph{Results}
As summarized in \cref{tab:suppl_bb}, regression leaves the possible futures 3.89 and 4.50 pixels away from its prediction in the two worlds, whereas the samples of the stochastic model stay within 0.96 and 1.87 pixels of them.
\cref{fig:suppl_bb_curves} shows that this gap widens with the horizon, as the possible futures move apart and a single prediction can follow only one of them.
The stochastic model is ahead in both worlds, which suggests that sampling helps whether the uncertainty comes from the environment or from partial observability.

\begin{table}[h!]
    \centering
    \caption{\textbf{Regression against stochastic prediction in the bouncing-shape worlds.} \emph{Error}: distance (px) of a prediction to its nearest possible future. \emph{Recall error}: distance of each possible future to its nearest prediction, with 8 samples for the stochastic model.}
    \label{tab:suppl_bb}
    \footnotesize
    \begin{tabular}{l|cc|cc}
        \toprule
         & \multicolumn{2}{c|}{Regression} & \multicolumn{2}{c}{Stochastic} \\
        World & Error & Recall & Error & Recall \\
        \midrule
        Bar hidden                 & 1.05 & 3.89 & 0.55 & 0.96 \\
        Coin flip                  & 2.32 & 4.50 & 1.51 & 1.87 \\
        \bottomrule
    \end{tabular}
\end{table}

\begin{table}[h!]
    \centering
    \caption{\textbf{Goal-guided best-of-$K$ planning on RoboCasa-365.} Success rate (\%) on 200 new scenes per task, and the mean number of steps to success on the scenes that every run solves. The first row averages two runs without goal guidance: the plain policy and a random one of the 8 samples. The three tasks were selected on a separate set of scenes.}
    \label{tab:suppl_planning}
    \resizebox{\linewidth}{!}{%
    \begin{tabular}{l|ccc|c|c}
        \toprule
        Action choice & Water temp. & Lower heat & Toaster oven & Avg. & Steps $\downarrow$ \\
        \midrule
        Without goal   & 80.8 & 71.2 & 83.0 & 78.3 & 235 \\
        \rowcolor{oursrow}
        Goal best-of-8 & \textbf{85.0} & \textbf{79.5} & \textbf{88.0} & \textbf{84.2} & \textbf{220} \\
        \bottomrule
    \end{tabular}}
\end{table}

\begin{figure}[h!]
    \centering
    \includegraphics[width=\linewidth]{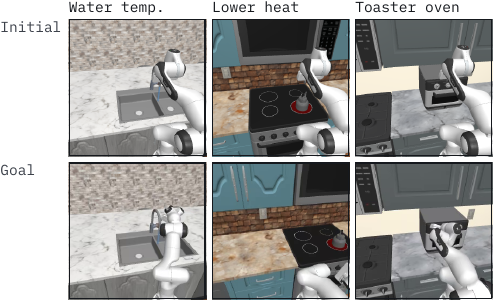}
    \caption{\textbf{The three planning tasks.} Initial observation and goal image of one evaluation scene per task. The robot turns the faucet handle, the stove knob, and the timer dial.}
    \label{fig:suppl_planning}
\end{figure}

\section{Planning with imagined futures}
\label{sec:suppl_planning}
Since \paperwam samples an action chunk together with the future latents it leads to, it can plan at test time without further training: we draw $K = 8$ samples at every plan, and execute the one whose imagined final latent is closest to the latent of a goal image.
The goal image is the final frame of a successful rollout in the same scene, and each sample imagines 64 steps ahead.
We screen 21 single-skill tasks for an effect of goal guidance, and the largest gains fall on tasks that turn a rotary control: a faucet handle, a stove knob, and a timer dial (\cref{fig:suppl_planning}).
These tasks involve neither subgoals nor a long horizon, but are challenging because they require precise positioning of the target object.
\cref{tab:suppl_planning} reports these three tasks on new scenes.
Goal-guided best-of-$K$ planning raises the average success rate from 78.3\% to 84.2\% and shortens the successful episodes from 235 to 220 steps.
This experiment is a proof of concept of whether the distance between the predicted latent and the goal latent can represent task progress and be used for planning.
For complex tasks that involve multiple subtasks, planning would need a more principled value function or a way to identify subgoals, which we leave for future work.

\section{Experimental details}
\label{sec:suppl_details}

\subsection{Real-robot results}
\label{sec:suppl_real_robot_results}
\label{sec:suppl_real_robot}
\begin{figure}[t!]
    \centering
    \includegraphics[width=\linewidth]{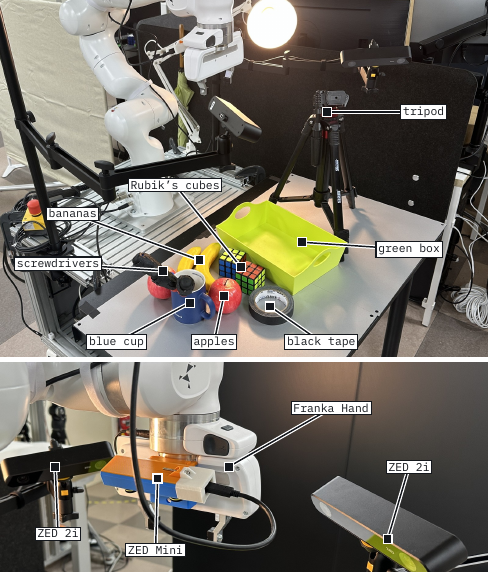}
    \caption{\textbf{Real-robot setup.} The objects of the five tasks, named as in the instructions (\textit{top}), and the gripper with the wrist camera and the two exterior cameras (\textit{bottom}). The apples are distractors.}
    \label{fig:suppl_real_setup}
\end{figure}

\paragraph{Hardware}
Our platform follows DROID~\cite{khazatsky2024droid} except for the gripper (\cref{fig:suppl_real_setup}) and the teleoperation device: a Franka FR3 arm carries a Franka Hand in place of the Robotiq gripper, with a ZED Mini camera on the wrist and two ZED 2i cameras at the sides of the workspace.
Demonstrations are teleoperated with a SpaceMouse instead of the Meta Quest controller.

\paragraph{Tasks}
\cref{tab:suppl_tasks} lists the five tasks with their language instructions, which every policy receives during inference; \cref{fig:suppl_real_robot,fig:suppl_real_robot_b,fig:suppl_real_robot_c} show a scene of each.

\begin{table}[h!]
    \centering
    \caption{\textbf{Real-robot tasks.} The language instruction given to every policy.}
    \label{tab:suppl_tasks}
    \resizebox{\linewidth}{!}{%
    \begin{tabular}{l|l}
        \toprule
        Task & Instruction \\
        \midrule
        Bananas to a bin      & Put the bananas in the green bin \\
        Stack cubes           & Stack the Rubik's cubes \\
        Empty a bin           & Pour the contents of the green box onto the table \\
        Screwdrivers to a cup & Put the screwdrivers in the blue cup \\
        Hang a tape           & Hang the black tape on the tripod \\
        \bottomrule
    \end{tabular}}
\end{table}

\paragraph{Evaluation}
Every policy drives the arm at 15\,Hz, following DROID~\cite{khazatsky2024droid} setup.
An operator labels each rollout as a success or, for a failed rollout, with the partial score of its rubric (\cref{tab:suppl_rubric}).
\begin{table*}[t!]
    \centering
    \caption{\textbf{Scoring rubrics of the real-robot tasks.} The score of a rollout is that of the last stage it completed; 100 is a success.}
    \label{tab:suppl_rubric}
    \footnotesize
    \newcommand{\rubst}[2]{\textbf{#1}&#2\\}%
    \newcommand{\rubcell}[2]{\begin{tabular}[t]{@{}r@{\hspace{0.5em}}>{\raggedright\arraybackslash}p{#1}@{}}#2\end{tabular}}
    \begin{tabular}{@{}lllll@{}}
        \toprule
        Bananas to a bin & Stack cubes & Empty a bin & Screwdrivers to a cup & Hang a tape \\
        \midrule
        \rubcell{0.15\linewidth}{%
            \rubst{25}{first banana lifted}
            \rubst{50}{first banana released inside the box}
            \rubst{75}{second banana lifted}
            \rubst{100}{both bananas inside the box at the end}} &
        \rubcell{0.17\linewidth}{%
            \rubst{25}{a cube lifted}
            \rubst{50}{the held cube reaches the top of the other cube}
            \rubst{75}{released on top, but the stack falls within 2\,s}
            \rubst{100}{still stacked 2\,s after release}} &
        \rubcell{0.15\linewidth}{%
            \rubst{25}{gripper closed on the rim of the box}
            \rubst{50}{box lifted off the table}
            \rubst{75}{box tilted past 45$^\circ$}
            \rubst{100}{the apple rests on the table outside the box}} &
        \rubcell{0.13\linewidth}{%
            \rubst{33}{one screwdriver in the cup}
            \rubst{66}{two in the cup}
            \rubst{100}{all three in the cup}} &
        \rubcell{0.10\linewidth}{%
            \rubst{0}{fail}
            \rubst{100}{success}} \\
        \bottomrule
    \end{tabular}
\end{table*}
\cref{tab:suppl_real_robot} lists the success rate and the average score of every policy on each task of the real-robot evaluation (\cref{fig:real_robot}), and \cref{fig:suppl_real_robot,fig:suppl_real_robot_b,fig:suppl_real_robot_c} in \cref{sec:suppl_real_rollouts} show example rollouts.

\begin{table}[h!]
    \centering
    \caption{\textbf{Real-robot results per task.} Success rate (\%) / average score of each policy, with 10 rollouts per task and policy. A success scores 100 and a failed rollout keeps the partial score of its rubric.}
    \label{tab:suppl_real_robot}
    \resizebox{\linewidth}{!}{%
    \begin{tabular}{l|ccccc|c}
        \toprule
        Policy & Banana & Cubes & Empty & Drivers & Tape & Overall \\
        \midrule
        $\pi_{0.5}$~\cite{black2025pi05}        & 90.0 / 95.0 & 70.0 / 82.5 & 90.0 / 97.5 & 10.0 / 49.6 & 60.0 / 60.0 & 64.0 / 76.9 \\
        Cosmos3-Edge~\cite{agarwal2026cosmos}   & 80.0 / 90.0 & 80.0 / 90.0 & 90.0 / 95.0 & 50.0 / 69.8 & 60.0 / 60.0 & 72.0 / 81.0 \\
        \rowcolor{oursrow}
        \paperwam                               & \textbf{100 / 100} & \textbf{100 / 100} & \textbf{90.0 / 95.0} & \textbf{50.0 / 79.7} & \textbf{70.0 / 70.0} & \textbf{82.0 / 88.9} \\
        \bottomrule
    \end{tabular}}
\end{table}

\subsection{Model instantiations and training hyperparameters}
\label{sec:suppl_instantiations}
\label{sec:suppl_hparams}

\begin{table*}[t]
    \centering
    \caption{\textbf{Instantiation and training of \paper in each setting.}
    The forecasting case uses Waymo and the action-conditioned case uses RECON.
    The WAM case uses RoboCasa, with one model trained on RoboCasa alone and one pretrained on a multi-robot mixture (Pretraining) and then fine-tuned on RoboCasa (\cref{sec:experiment}).
    Sizes are width / heads / layers, and $-$ means not applicable.
    The denoising head is a stack of cross-attention decoder blocks: queries read the noisy latent and attend to the MoT denoiser's output tokens.
    Every setting trains with AdamW at weight decay 0.01, and the backbone learns at 0.1 times the learning rate.
    The batch size is the total over GPUs, and the loss weights follow \cref{eq:total}.
    The sampler steps are Euler steps per block; the model fine-tuned for RoboLab samples with 5.
    $\dagger$: 0.999 at the start, 0.9999 from step 70k and 0.99999 from step 300k.
    $\ddagger$: the learning rate stays constant after the warmup, and the decay takes 10\% of the steps before it (\eg 60k steps after 600k).}
    \label{tab:settings}
    \footnotesize
    \setlength{\tabcolsep}{6pt}
    \begin{tabular}{l|c|c|c|c|c}
        \toprule
         & Forecasting & Action-conditioned & \multicolumn{3}{c}{WAM} \\
         & Waymo & RECON & RoboCasa alone & Pretraining & Fine-tuned \\
        \midrule
        Action tokens in input & \xmark & \cmark & \cmark & \cmark & \cmark \\
        Action tokens in output & \xmark & \xmark & \cmark & \cmark & \cmark \\
        Action chunk $K$ & $-$ & 1 & 16 & 16 & 16 \\
        \midrule
        MoT denoiser size & 768 / 12 / 12 & 768 / 12 / 12 & 1024 / 16 / 24 & 1152 / 18 / 28 & 1152 / 18 / 28 \\
        Language cross-attention & \xmark & \xmark & \cmark & \cmark & \cmark \\
        Backbone (DINOv3) & ViT-S/16 & ViT-S/16 & ViT-S/16 & ViT-B/16 & ViT-B/16 \\
        Image size, cameras & 512, 1 & 224, 1 & 224, 3 & 224, 3 & 224, 3 \\
        Token merge at denoiser input & $2 \times 2$ & $-$ & $2 \times 2$ & $2 \times 2$ & $2 \times 2$ \\
        Latent frames $T$, block size $F$ & 16, 1 & 12, 1 & 5, 2 & 5, 2 & 5, 2 \\
        Latent noise shift & 13 & 13 & 13 & 18 & 18 \\
        \midrule
        Denoising head size & 1536 / 24 / 2 & 1536 / 24 / 2 & 1536 / 24 / 2 & 1536 / 24 / 2 & 1536 / 24 / 2 \\
        \midrule
        Slow target decay $d$ & $-$ & $-$ & 0.999 & 0.99999$^\dagger$ & 0.99999 \\
        \midrule
        Skip condition & offset & offset, displacement & action chunks & action chunks & action chunks \\
        Skip targets past the clip & \xmark & \xmark & \cmark & \cmark & \cmark \\
        Skip head at test time & \xmark & \cmark & \xmark & $-$ & \xmark \\
        \midrule
        Learning rate & $2 \times 10^{-4}$ & $2 \times 10^{-4}$ & $10^{-4}$ & $10^{-4}$ & $10^{-4}$ \\
        AdamW $\beta_1, \beta_2$ & 0.9, 0.999 & 0.9, 0.999 & 0.9, 0.95 & 0.9, 0.95 & 0.9, 0.95 \\
        Schedule & cosine & cosine & cosine & warmup-stable-decay$^\ddagger$ & cosine \\
        Warmup steps & 1k & 1k & 10k & 10k & 5k \\
        Batch size, GPUs & 32, 4 & 64, 1 & 128, 4 & 384, 24 & 128, 8 \\
        Training steps & 36k & 72k & 200k & 660k & 200k \\
        Loss weights $\lambda_z, \lambda_a, \lambda_s$ & 1, 0, 1 & 1, 0, 1 & 1, 1, 1 & 1, 1, 1 & 1, 1, 1 \\
        Sampler steps at test time & 10 & 16 & 10 & $-$ & 10 \\
        \bottomrule
    \end{tabular}
\end{table*}

\Cref{tab:settings} lists how \paper is instantiated and trained in each setting.

\paragraph{Further architecture details}
In the WAM, the first latent is an observation at test time, so we keep it at $\tau = 0$ and leave it out of $\mathcal{L}_z$, whereas the forecasting and navigation models denoise it as a block without context.
The skip head is dropped at test time in forecasting and manipulation, and only the navigation model keeps it, since its planner jumps with it to the last frame of a candidate (\cref{sec:suppl_protocols}).

\subsection{Pretraining data}
\label{sec:suppl_data}
\Cref{tab:suppl_data} lists the data used for pretraining, for the forecasting and planning models, and for fine-tuning.
The pretraining mixture of \paperwam holds 4,478 hours of video from six sources, which the main text rounds to 4,500 hours.
The fine-tuning for RoboCasa-365 and for RoboLab reuses the RoboCasa-365 and DROID data of the mixture.

\begin{table}[h!]
    \centering
    \caption{\textbf{Training data.}
    Number of episodes and hours of video in each dataset.
    The pretraining mixture is counted after filtering.
    Open X-Embodiment contributes 12 datasets: Fractal, BC-Z, FurnitureBench, Bridge, Stanford Hydra, FMB, Austin Sailor, Berkeley Autolab UR5, Taco Play, NYU Franka Play, Jaco Play, and Kuka.
    For Waymo, an episode is the video of one of the five cameras of a driving segment.}
    \label{tab:suppl_data}
    \footnotesize
    \begin{tabular}{l|l|rr}
        \toprule
        Use & Dataset & Episodes & Hours \\
        \midrule
        Pretraining & AgiBot World~\cite{bu2025agibot} & 151,862 & 1,971 \\
        & RoboCOIN~\cite{wu2025robocoin} & 149,664 & 959 \\
        & RoboCasa-365~\cite{nasiriany2026robocasa365} & 32,040 & 398 \\
        & DROID~\cite{khazatsky2024droid} & 74,546 & 329 \\
        & Open X-Embodiment~\cite{oneill2024open} & 192,049 & 704 \\
        & MimicGen~\cite{mandlekar2023mimicgen} & 26,000 & 117 \\
        \cmidrule{2-4}
        & Total & 626,161 & 4,478 \\
        \midrule
        Forecasting & Waymo~\cite{sun2020scalability} & 3,990 & 21 \\
        Planning & RECON~\cite{shah2021rapid} & 9,468 & 34 \\
        \midrule
        Fine-tuning & RoboCasa-365~\cite{nasiriany2026robocasa365} & 32,040 & 398 \\
        & DROID~\cite{khazatsky2024droid} & 74,546 & 329 \\
        & RoboTwin, clean~\cite{chen2026robotwin} & 2,500 & 10 \\
        & RoboTwin, randomized~\cite{chen2026robotwin} & 25,000 & 103 \\
        & Real robot & 100 & 0.9 \\
        \bottomrule
    \end{tabular}
\end{table}

\paragraph{Action and state space}
All sources of the mixture share one 80-dimensional space for actions and proprioception, which lets single-arm, bimanual, dexterous and mobile robots train one model.
Each arm takes a block that holds the displacement of its end effector, the rotation in the 6D representation and the gripper opening, and further blocks hold the second arm and the hands.
The last block serves mobile manipulators: its action dimensions hold the base velocity and torso height commands, and its state dimensions hold the pose and speed of the base.
The proprioception token carries the absolute pose in the same layout, and the dimensions that a robot lacks are masked out of the action loss.
The displacements are normalized by the 1st and 99th percentiles of their dataset, and a camera view that a dataset lacks is filled with zeros.

\paragraph{Filtering and sampling}
We remove idle frames from every source before sampling.
A stretch in which no part of the robot moves for one second or longer is cut, and an episode that loses more than 70\% of its frames is dropped; for DROID we instead adopt the idle filter of $\pi_{0.5}$~\cite{black2025pi05}.
A training clip is then drawn from each source in proportion to the number of clips that the source holds, with no further weighting.

\paragraph{Fine-tuning}
The model of each simulation benchmark is fine-tuned from the pretrained one and keeps its action space.
The fine-tuning on RoboCasa-365 and on DROID keeps the filter of pretraining as well.
For RoboTwin, we train on whole episodes at a resolution of $192 \times 256$ with a batch size of 256, on 50 clean demonstrations per task for the clean-only model and on 500 randomized ones per task in addition for the full model.

\subsection{Forecasting and planning protocols}
\label{sec:suppl_protocols}
The forecasting and planning results of \cref{tab:waymo} follow the protocols of FlowWM~\cite{porcher2026flow} and NWM~\cite{bar2025navigation}, respectively, and this section describes both together with the points where our evaluation departs from them.

\subsubsection{Forecasting on Waymo}
We follow the forecasting protocol of FlowWM~\cite{porcher2026flow}: a clip holds 16 frames at 10\,Hz, of which the model observes the first 4 and forecasts the remaining 12, that is, 1.2 seconds of future.
The evaluation covers the full validation split, 12,105 clips pooled over the five cameras.
A stochastic model draws 16 futures per clip from independent noise and rolls each out frame by frame with 10 Euler steps per frame, without the skip head.
A Plain-DETR head~\cite{lin2023detr} then detects vehicles, pedestrians and cyclists in each forecast latent.
For every clip, the futures are ranked by their detection quality over the 12 forecast frames, and the detections of the best one enter the COCO evaluation~\cite{lin2014microsoft}, from which we report AP$_L$, the AP of large objects.
A deterministic model commits a single future, which is scored directly.
The detection head is trained after the world model, on the clean latents of its frozen encoder, for 10 epochs.
Each model with an encoder trained end to end has its own head, whereas the models with a frozen encoder share one head trained on the pretrained encoder.
The oracle column applies the head to the latents of the real future frames and thus measures how well the encoder alone supports detection.
Since FlowWM releases the weights of neither its predictor nor its detection head, we retrain both for the FlowWM row.

\subsubsection{Planning on RECON}
We follow the planning protocol of NWM on its 100 planning problems of RECON.
Unlike NWM, which is trained on large-scale egocentric video, our models are trained on RECON alone (\cref{tab:suppl_data}).
Each problem gives 4 context frames and a goal image taken 8 frames later, which is 2 seconds ahead at 4 frames per second, and all images are resized to $224 \times 224$.

The planner is the cross-entropy method~\cite{de2005cem} with the settings of NWM.
A candidate is a per-step displacement that is held constant over the 8 planned steps, together with a turn at the last step.
The planner samples 80 candidates from a Gaussian, scores each by the cost of its rollout averaged over 3 runs of the world model, and refits the Gaussian to the 5 candidates of lowest cost.
It runs a single such iteration and returns the mean of the refitted Gaussian as the plan.
We report the absolute trajectory error (ATE) and the relative pose error (RPE)~\cite{sturm2012evaluating} between the planned and the real trajectory over the 8 poses, averaged over the problems.
The ATE is the root mean square error of the positions, and the RPE is that of the displacements between consecutive poses.
The planner is the same for every row of \cref{tab:nav}, so the rows differ only in the world model that rolls a candidate out and in the cost that scores it.

NWM rolls a candidate out frame by frame with 250 diffusion steps per frame, decodes the last frame to pixels, and takes its LPIPS~\cite{zhang2018unreasonable} distance to the goal image as the cost.
Our models never decode: the skip head predicts the latent of the last frame from the context in one jump, conditioned on the displacement composed over the planned steps, and the cost is the mean squared distance between this latent and the latent of the goal image.
The stochastic models denoise this latent with 16 Euler steps, and the deterministic ones predict it in a single pass.
A candidate thus costs one pass of the denoiser, which makes the search far cheaper than a frame-by-frame rollout.
For the NWM row, we run the CDiT-B model of NWM at 200k training steps with its SD-VAE~\cite{rombach2022high} in this planner, whereas the NWM paper reports CDiT-XL.

\subsection{Simulation benchmarks}
\label{sec:suppl_benchmarks}
All three benchmarks are evaluated in closed loop, and an episode counts as a success by the check of the benchmark itself.
On RoboCasa-365~\cite{nasiriany2026robocasa365}, we evaluate the 50 target tasks of its leaderboard, 18 atomic, 16 composite-seen and 16 composite-unseen ones, with 50 episodes per task.
The ablations use the 18 atomic tasks alone, with 50 episodes per task on the same scenes for every model.
On RoboTwin~\cite{chen2026robotwin}, each of the 50 bimanual tasks is run for 100 trials in clean scenes and for 100 trials in randomized scenes.
RoboLab~\cite{yang2026robolab} holds 120 tasks, of which 64 are easy, 39 moderate and 17 complex, and we run 10 episodes per task with the default instructions.
Its policies are trained on DROID and never see the simulator, so our model for RoboLab is the one fine-tuned on DROID.

\paragraph{Validation of the evaluation setup}
Our RoboCasa-365 and RoboLab evaluations follow the official protocol of each benchmark in every respect, including the harness of the RoboCasa ablations.
To validate both setups, we evaluate publicly released checkpoints of $\pi_0$~\cite{black2025pi0}, $\pi_{0.5}$~\cite{black2025pi05}, GR00T N1.5~\cite{bjorck2025gr00t} and Diffusion Policy~\cite{chi2023diffusionpolicy} with them and compare the success rates with the officially reported ones in \cref{tab:suppl_repro}.
On the atomic tasks of RoboCasa-365, $\pi_{0.5}$ reaches 39.7\% against 39.6\% on the leaderboard, and on RoboLab 28.2\% against the reported 28.0\%.
GR00T N1.5 and Diffusion Policy agree with the leaderboard to a similar degree.
Both setups therefore reproduce the official numbers closely.
The remaining differences may come from the version of the graphics driver or from nondeterminism within the simulator.

\begin{table}[h!]
    \centering
    \caption{\textbf{Validation of the evaluation setup.} Success rate (\%) of publicly released checkpoints as officially reported and as reproduced with our setup.}
    \label{tab:suppl_repro}
    \footnotesize
    \setlength{\tabcolsep}{4pt}
    \begin{tabular}{ll|cc}
        \toprule
        Benchmark & Policy & Official & Reproduced \\
        \midrule
        RoboCasa-365, atomic & $\pi_{0.5}$~\cite{black2025pi05} & 39.6 & 39.7 \\
        RoboCasa-365, atomic & GR00T N1.5~\cite{bjorck2025gr00t} & 50.7 & 48.6 \\
        RoboCasa-365, atomic & Diffusion Policy~\cite{chi2023diffusionpolicy} & 15.7 & 15.4 \\
        RoboLab, total       & $\pi_{0.5}$~\cite{black2025pi05} & 28.0 & 28.2 \\
        \bottomrule
    \end{tabular}
\end{table}

\section{More qualitative results}
\label{sec:suppl_qualitative}

In all latent visualizations in this paper, the latent is first normalized by subtracting the mean token of each spatial position, computed over a held-out split, and the first three principal components of the result are shown as RGB.
The subtraction serves to make the maps clearer: it removes the part of the latent that correlates with the position of the token within the frame.

\subsection{Predicted latents in forecasting and planning}
\label{sec:suppl_latent_examples}

\begin{figure*}[p]
    \centering
    \includegraphics[width=\linewidth]{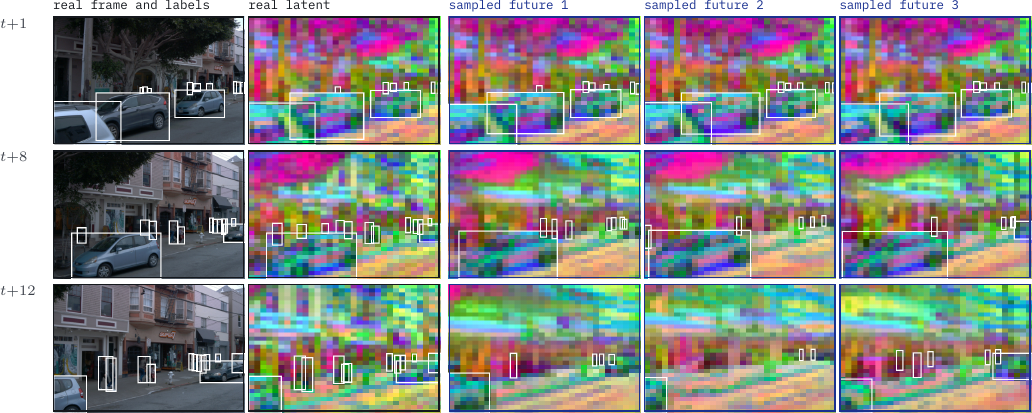}
    \caption{\textbf{Sampled futures on Waymo.} A clip of the front-left camera at forecast frames 1, 8 and 12: the real frame with its labeled boxes, the latent of the real frame, and three of the 16 sampled futures, chosen as those that differ most at the last frame. Latents are shown by PCA, and the boxes on a latent are those that the detection head finds in it.}
    \label{fig:suppl_waymo_latents}
\end{figure*}

\begin{figure*}[p]
    \centering
    \includegraphics[width=\linewidth]{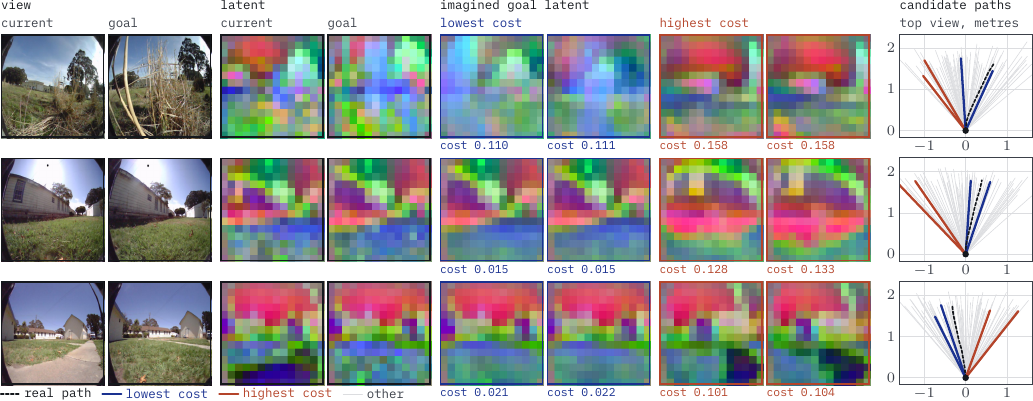}
    \caption{\textbf{Imagined goals in planning on RECON.} Three planning problems: the current and goal views, their latents, the goal latents that \paper imagines for the two candidate trajectories of lowest and the two of highest planning cost among the 80 candidates, with the cost under each, and all candidate paths seen from above. Latents are shown by PCA.}
    \label{fig:suppl_nav_latents}
\end{figure*}

\cref{fig:suppl_waymo_latents,fig:suppl_nav_latents} show the latents that the forecasting and planning models of \paper predict.
On Waymo, the futures sampled from the same context agree on the first forecast frame and then depart from each other: the parked cars leave the view in every future, while the pedestrians on the sidewalk are placed differently in each, so the detection head returns a different set of boxes for each future.
On RECON, the planner scores a candidate trajectory by the distance between the latent imagined at its end and the latent of the goal view.
The latents imagined for the candidates of lowest cost resemble the goal latent and their paths follow the real one, whereas those of the candidates of highest cost show a different layout of the scene and steer away from it.

\subsection{More imagined futures}
\label{sec:suppl_qual_rollouts}

\begin{figure*}[p]
    \centering
    \includegraphics[width=\linewidth]{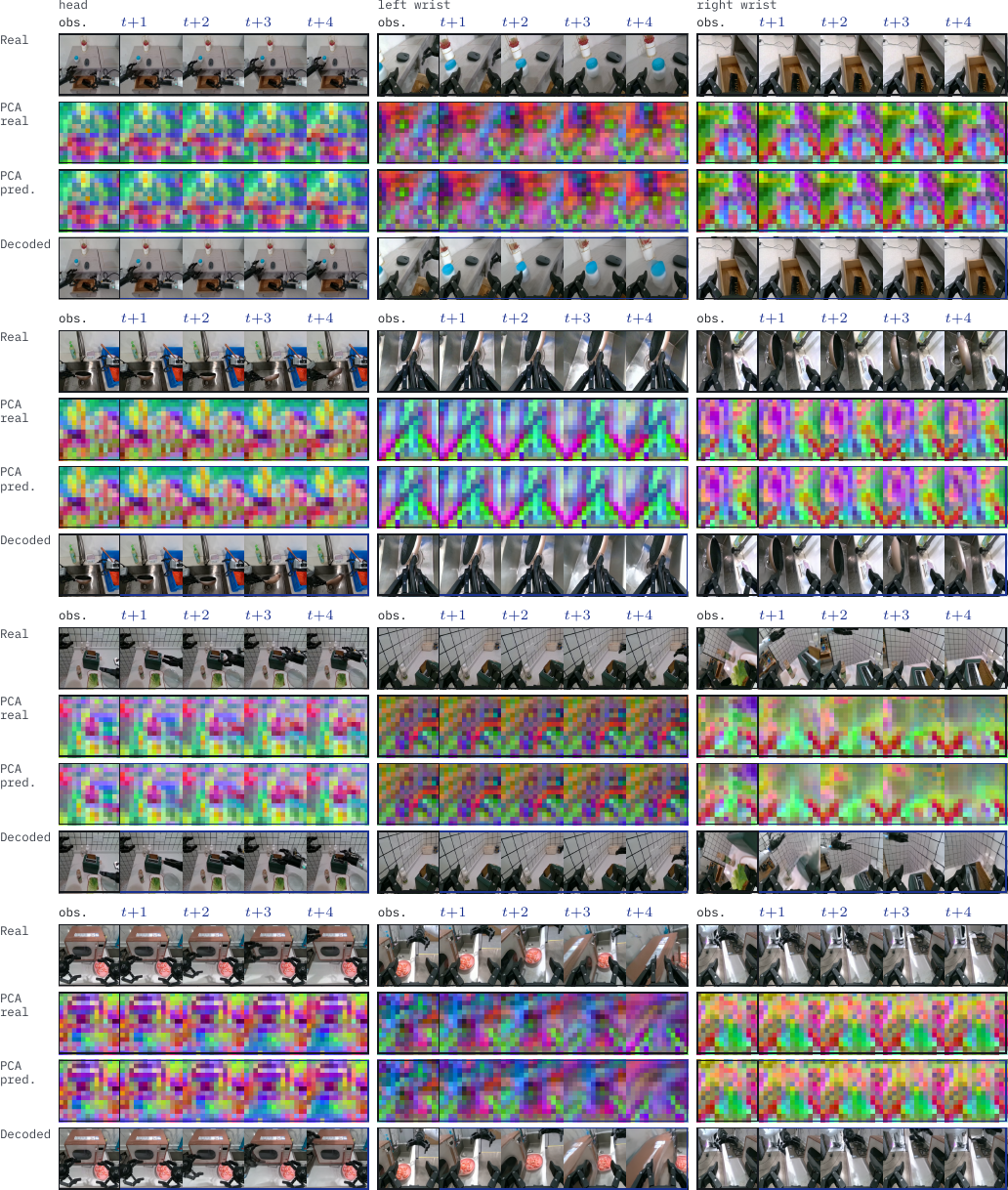}
    \caption{\textbf{More imagined futures.} Four more held-out AgiBot~\cite{bu2025agibot} clips, shown as in \cref{fig:qual_latent_decoding}: for the head and both wrist cameras, the real frames, the PCA of their latents, the PCA of the latents that \paperwam predicts from the observed latent (obs.) and the recorded actions, and the predicted latents decoded to pixels. Both PCA rows share one basis and one color scale.}
    \label{fig:suppl_qual_rollouts}
\end{figure*}

\cref{fig:suppl_qual_rollouts} shows four more clips in the format of \cref{fig:qual_latent_decoding}, rolled out and decoded by the same world model and pixel decoder.

\subsection{Real-robot rollouts}
\label{sec:suppl_real_rollouts}
\begin{figure*}[p]
    \centering
    \includegraphics[width=\linewidth]{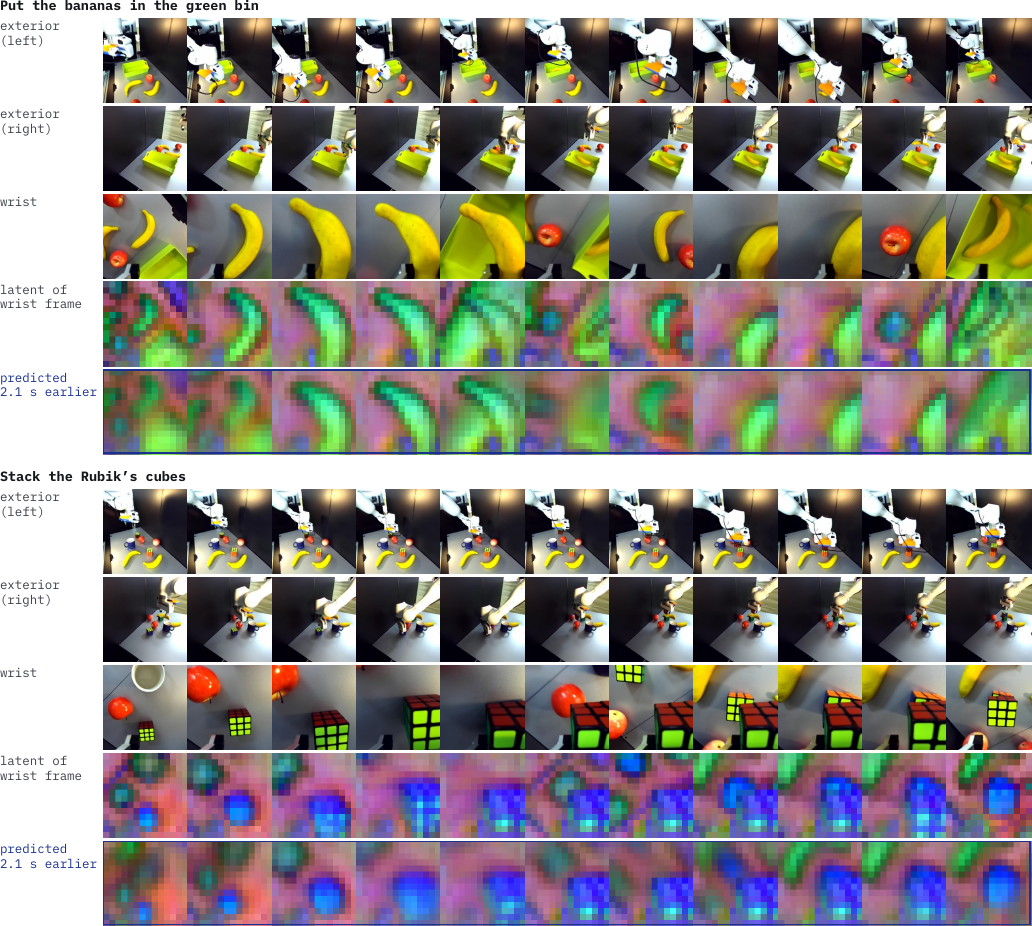}
    \caption{\textbf{Real-robot rollouts of \paperwam with its predicted latents.} For each task, a successful rollout seen from the two exterior cameras and from the wrist camera, one timestep per column. Under each wrist frame is the latent of the encoder for that frame and, framed in blue, the prediction of the same latent that the model made 32 control steps (2.1\,s) earlier, from the observation at that time. Latents are shown by their first three principal components, with the basis computed on the training frames after the mean token of each position is removed.}
    \label{fig:suppl_real_robot}
\end{figure*}

\begin{figure*}[p]
    \centering
    \includegraphics[width=\linewidth]{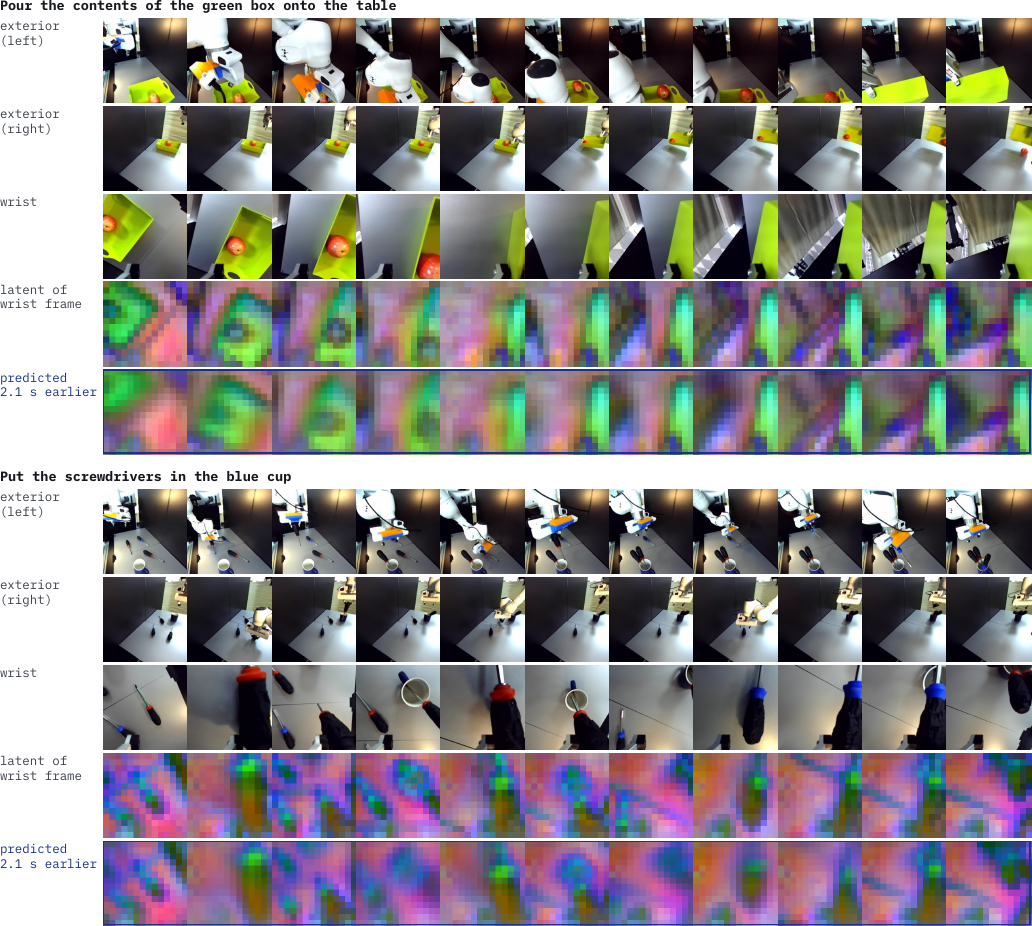}
    \caption{\textbf{Real-robot rollouts of \paperwam, continued.} Two further tasks, as in \cref{fig:suppl_real_robot}.}
    \label{fig:suppl_real_robot_b}
\end{figure*}

\begin{figure*}[tp]
    \centering
    \includegraphics[width=\linewidth]{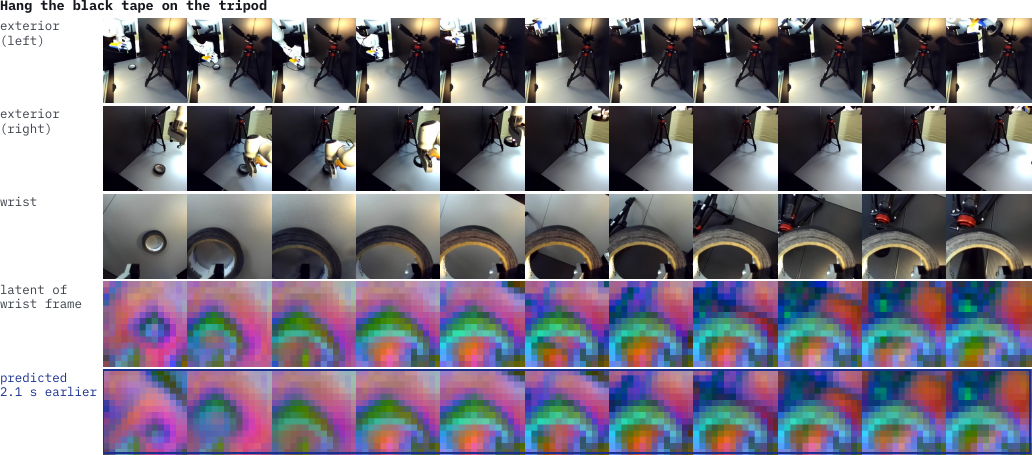}
    \caption{\textbf{Real-robot rollouts of \paperwam, continued.} The tape task, as in \cref{fig:suppl_real_robot}.}
    \label{fig:suppl_real_robot_c}
\end{figure*}

\cref{fig:suppl_real_robot,fig:suppl_real_robot_b,fig:suppl_real_robot_c} show one successful rollout of \paperwam per task from its three cameras, together with the future it predicts while acting.
Below each wrist frame are the latent that the encoder extracts from the frame and the latent that the model predicted for that timestep 2.1\,s earlier.
The prediction follows the real future throughout every rollout: objects and the gripper appear in the predicted latent where the wrist camera later observes them, also when the view changes completely between the plan and the predicted frame.

\section{Extended comparison}
\label{sec:suppl_extended}
\cref{tab:suppl_lb} places \paperwam among all entries with public weights on each benchmark, of which \cref{tab:wam_sr} lists a subset.
RoboCasa-365 and RoboLab maintain official leaderboards, and for the Full setting of RoboTwin, which has none, we follow the comparison of OpenWAM~\cite{wang2026openwam}.
We leave out entries whose weights are not public and agentic systems that wrap a policy in a planning harness.

\newsavebox{\lbRC}\newsavebox{\lbRT}\newsavebox{\lbRL}
\begin{table*}[t]
    \centering
    \captionsetup[subtable]{position=top, skip=3pt}
    \caption{\textbf{Full leaderboards.} Success rate (\%) of \paperwam among the entries with public weights on each benchmark, sorted by Total or Avg. The \paperwam rows are our evaluations of \cref{tab:wam_sr}. Columns follow \cref{tab:wam_sr}; in (b), models are fine-tuned on clean and randomized scenes, and Avg is the mean of the clean and randomized scenes.}
    \label{tab:suppl_lb}
    \footnotesize
    \setlength{\tabcolsep}{3pt}
    \sbox{\lbRC}{\begin{tabular}[t]{ll|cccc}
        \toprule
        Model & Type & Total & Atomic & Comp.-S & Comp.-U \\
        \midrule
        WorldDreamer v5~\cite{wu2026worlddreamer} & WAM & 57.5 & 82.0 & 56.0 & 31.3 \\
        Xiaomi-Robotics-1~\cite{team2026xiaomi} & VLA & 57.4 & 80.2 & 57.1 & 32.1 \\
        LoopWAM~\cite{guo2026loopwam} & WAM & 48.5 & 78.0 & 48.3 & 15.4 \\
        PatchWAM~\cite{wang2026action} & WAM & 47.6 & 78.7 & 46.4 & 13.8 \\
        \rowcolor{oursrow}
        \paperwam & WAM & 47.6 & 82.8 & 45.4 & 10.4 \\
        ABot-M0.5~\cite{chen2026abot} & WAM & 40.3 & 75.6 & 37.7 & 3.3 \\
        PRTS~\cite{zhang2026prts} & VLA & 39.6 & 66.3 & 30.3 & 18.8 \\
        RLDX-1~\cite{kim2026rldx} & VLA & 36.0 & 67.6 & 27.9 & 8.5 \\
        WorldDreamer~\cite{wu2026worlddreamer} & WAM & 35.3 & 66.3 & 26.7 & 9.0 \\
        GR00T N1.5~\cite{bjorck2025gr00t} & VLA & 23.9 & 50.7 & 14.8 & 2.7 \\
        LY-GWM~\cite{ma2026lygwm} & VLA+WM & 23.6 & 48.3 & 16.3 & 3.1 \\
        GR00T N1.6~\cite{bjorck2025gr00t} & VLA & 21.9 & 51.1 & 9.4 & 1.7 \\
        GigaWorld-Policy 0.1~\cite{ye2026gigaworld} & WAM & 20.7 & 44.4 & 11.8 & 2.9 \\
        $\pi_{0.5}$~\cite{black2025pi05} & VLA & 16.9 & 39.6 & 7.1 & 1.2 \\
        $\pi_0$~\cite{black2025pi0} & VLA & 14.8 & 34.6 & 6.1 & 1.1 \\
        Diffusion Policy~\cite{chi2023diffusionpolicy} & -- & 6.1 & 15.7 & 0.2 & 1.3 \\
        \bottomrule
    \end{tabular}}%
    \sbox{\lbRT}{\begin{tabular}[t]{ll|ccc}
        \toprule
        Model & Type & Clean & Rand. & Avg \\
        \midrule
        ABot-M0.5~\cite{chen2026abot} & WAM & 94.00 & 94.20 & 94.10 \\
        OpenWAM~\cite{wang2026openwam} & WAM & 93.74 & 93.46 & 93.60 \\
        ImageWAM~\cite{zhang2026imagewam} & WAM & 93.20 & 93.56 & 93.38 \\
        Galaxea G0.5~\cite{liu2026g05} & VLA & 93.70 & 92.80 & 93.25 \\
        \rowcolor{oursrow}
        \paperwam & WAM & 92.94 & 92.00 & 92.47 \\
        LingBot-VA~\cite{li2026causal} & WAM & 92.93 & 91.55 & 92.24 \\
        Fast-WAM~\cite{yuan2026fastwam} & WAM & 91.90 & 91.80 & 91.85 \\
        StarVLA~\cite{community2026starvla} & VLA & 88.18 & 88.32 & 88.25 \\
        Motus~\cite{bi2026motus} & WAM & 88.66 & 87.02 & 87.84 \\
        ABot-M0~\cite{yang2026abot} & VLA & 86.06 & 85.08 & 85.57 \\
        $\pi_{0.5}$~\cite{black2025pi05} & VLA & 82.70 & 76.80 & 79.75 \\
        X-VLA~\cite{zheng2026xvla} & VLA & 72.80 & 72.84 & 72.82 \\
        \bottomrule
    \end{tabular}}%
    \sbox{\lbRL}{\begin{tabular}[t]{ll|cccc}
        \toprule
        Model & Type & Total & Easy & Moderate & Complex \\
        \midrule
        Praxis-1~\cite{runway2026praxis1} & WAM & 46.2 & 46.9 & 47.9 & 40.0 \\
        FLUX 3 Action~\cite{bfl2026flux3action} & WAM & 42.9 & 49.1 & 39.2 & 28.2 \\
        Atomic-WAM~\cite{shi2026atomicwam} & VLM+WAM & 39.6 & 44.4 & 40.5 & 19.4 \\
        Cosmos3-Nano~\cite{agarwal2026cosmos} & WAM & 36.8 & 40.6 & 35.4 & 25.3 \\
        $\pi_{0.5}$~\cite{black2025pi05} & VLA & 28.0 & 29.7 & 31.5 & 13.5 \\
        DreamZero~\cite{ye2026world} & WAM & 25.7 & 26.1 & 30.0 & 14.1 \\
        \rowcolor{oursrow}
        \paperwam & WAM & 24.7 & 22.8 & 29.7 & 20.0 \\
        Cosmos3-Edge~\cite{agarwal2026cosmos} & WAM & 22.9 & 25.6 & 23.3 & 11.8 \\
        $\pi_{0}$-FAST~\cite{pertsch2025fast} & VLA & 15.5 & 20.2 & 13.3 & 2.9 \\
        GR00T N1.6~\cite{bjorck2025gr00t} & VLA & 7.2 & 8.8 & 7.9 & 0.0 \\
        $\pi_0$~\cite{black2025pi0} & VLA & 5.0 & 7.2 & 3.6 & 0.0 \\
        PaliGemma-binning~\cite{beyer2024paligemma} & VLA & 3.4 & 3.4 & 4.9 & 0.0 \\
        \bottomrule
    \end{tabular}}%
    \edef\lbSum{\number\dimexpr\wd\lbRC+\wd\lbRT+\wd\lbRL\relax}%
    \edef\lbAvail{\number\dimexpr\linewidth-24pt\relax}%
    \newcommand{\lbfit}[1]{\resizebox{\dimexpr\wd#1*\lbAvail/\lbSum\relax}{!}{\usebox{#1}}}%
    \subcaptionbox{RoboCasa-365~\cite{nasiriany2026robocasa365}\label{tab:suppl_lb_robocasa}}{\lbfit{\lbRC}}\hfill
    \subcaptionbox{RoboTwin, Full~\cite{chen2026robotwin}\label{tab:suppl_lb_robotwin}}{\lbfit{\lbRT}}\hfill
    \subcaptionbox{RoboLab~\cite{yang2026robolab}\label{tab:suppl_lb_robolab}}{\lbfit{\lbRL}}
\end{table*}

\clearpage
\twocolumn

{
    \small
    \bibliographystyle{ieeenat_fullname}
    \bibliography{main}
}

\end{document}